\documentclass[letterpaper]{article}
\usepackage{aaai2027}
\usepackage[hyphens]{url}
\usepackage{graphicx}
\usepackage{natbib}
\usepackage{caption}
\usepackage{algorithm}
\usepackage{algorithmic}
\usepackage{booktabs}
\usepackage{makecell}
\usepackage{amsmath}
\usepackage{amssymb}
\usepackage{amsthm}
\usepackage{booktabs}
\usepackage{tabularx}
\usepackage{array}
\newcommand{\vx}{\boldsymbol{x}}
\newcommand{\vc}{\boldsymbol{c}}
\newcommand{\vg}{\boldsymbol{g}}
\newcommand{\vdelta}{\boldsymbol{\Delta}}
\newcommand{\vs}{\boldsymbol{s}}
\newcommand{\vz}{\boldsymbol{z}}

\newcommand{\cX}{\mathcal{X}}
\newcommand{\cD}{\mathcal{D}}
\newcommand{\cG}{\mathcal{G}}
\newcommand{\cT}{\mathcal{T}}
\newcommand{\R}{\mathbb{R}}
\newcommand{\E}{\mathbb{E}}

\title{Local Beats Global: Exploiting Low-Fidelity Structure in High-Dimensional Multi-Fidelity Bayesian Optimisation}

\author{
    Md Masud Ahmad\textsuperscript{\rm 1},
    Yu Zhang\textsuperscript{\rm 2},
    Marco Discacciati\textsuperscript{\rm 3},
    He Haitao\textsuperscript{\rm 1}\thanks{Corresponding author: h.he@lboro.ac.uk\protect\\ Code: \protect\url{https://github.com/masudradipur1996/SA-MFBO}}
}
\affiliations{
    \textsuperscript{\rm 1}School of Architecture, Building and Civil Engineering, Loughborough University, Loughborough, United Kingdom\\
    \textsuperscript{\rm 2}Department of Aeronautical and Automotive Engineering, Loughborough University, Loughborough, United Kingdom\\
    \textsuperscript{\rm 3}Department of Mathematical Sciences, Loughborough University, Loughborough, United Kingdom\\
}

\usepackage{etoolbox}
\providecommand{\valpha}{\boldsymbol{\alpha}}
\providecommand{\mA}{\mathbf{A}}
\providecommand{\mP}{\mathbf{P}}
\providecommand{\mR}{\mathbf{R}}
\providecommand{\vb}{\boldsymbol{b}}
\newtheorem{assumptionS}{Assumption}

\newtheorem{propS}{Proposition}

\newcommand{\mainsubsec}[2]{the \emph{#2} subsection of the
\emph{#1} section of the main paper}
\newcommand{\maineq}[1]{Eq.~(#1) of the main paper}

\nocopyright
\begin{document}
\maketitle


\begin{abstract}
Multi-fidelity Bayesian optimisation (MFBO) reduces the cost of expensive black-box optimisation by exploiting inexpensive lower-fidelity evaluations. Existing methods primarily use these evaluations to improve global surrogate refinement models, yet under sparse evaluation budgets in high-dimensional spaces, this strategy often becomes ineffective, causing canonical MFBO methods to underperform their single-fidelity counterparts. This raises a fundamental question: where does the value of lower-fidelity evaluations lie under sparse high-dimensional budgets? We hypothesise that their value lies in guiding local optimisation structure through reliable search directions rather than in improving global surrogate refinement models. To test this hypothesis, we propose Structure-Aware Multi-Fidelity Bayesian Optimisation (SA-MFBO), which integrates adaptive low-fidelity directional search with target-fidelity Bayesian optimisation. Our analysis is consistent with this hypothesis, showing that local directional rounds remain productive while the adaptive portfolio retains target-fidelity search. SA-MFBO achieves lower median error in $75\%$ of 92 comparisons across 12 benchmarks spanning from 1 to 180 dimensions, 2 fidelity regimes, and 4 baselines, attaining the best mean rank in both fidelity regimes and ranking best on the $d \ge 50$ benchmark group in both. Together, these findings are consistent with the hypothesis that, under sparse high-dimensional budgets, the value of lower-fidelity evaluations lies in their local exploitation through optimisation structure.

\end{abstract}

\section{Introduction}

\begin{figure}[t]
\centering
\includegraphics[width=\linewidth]{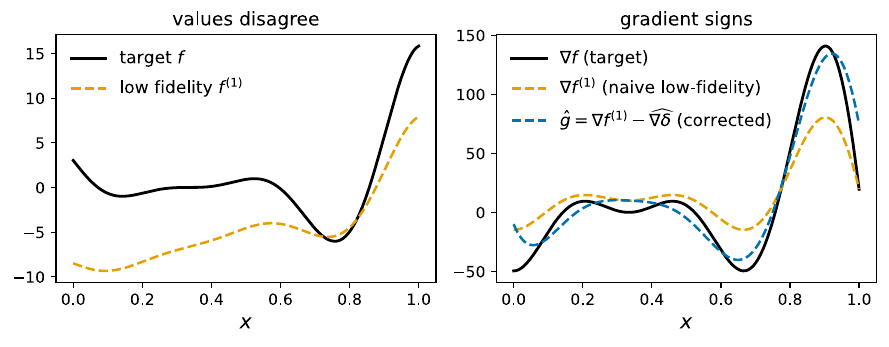}
\caption{The Forrester fidelity pair. Although the fidelities differ substantially in value, their local slopes agree over much of the domain. The discrepancy-corrected direction in
Eq.~\eqref{eq:corrected} improves sign agreement with the target
gradient, including near the optimum.}
\label{fig:forrester}
\end{figure}

Multi-fidelity Bayesian optimisation (MFBO) reduces the cost of expensive black-box optimisation by using inexpensive lower-fidelity evaluations. Existing surrogate-based MFBO methods predominantly use these evaluations to refine a global model of the target objective and select the next input and fidelity via an acquisition function \citep{kennedy2000predicting,takeno2020mfmes}. However, under sparse evaluation budgets and increasing dimensionality, this paradigm becomes problematic. With only a small number of observations relative to the dimension, ranking distant candidates reliably may be insufficient, leaving much of the domain weakly informed \citep{hvarfner2024vanilla}. Since acquisition decisions depend on these rankings, evaluations spent refining an inaccurate global surrogate may yield little progress at target fidelity. This suggests that the limitation may lie not only in how lower fidelities are modelled, but also in how lower-fidelity evaluations are exploited.

Existing research has largely pursued three complementary directions.  Refinement methods construct richer multi-fidelity surrogates, reliability methods reject unsuitable sources or proposals, and local methods use inexpensive evaluations to estimate gradients or search directions. However, these approaches differ substantially in methodology. Reliability mechanisms determine whether lower-fidelity information should be trusted, while local methods show that such information can guide movement near the incumbent. Collectively, these studies have focused on developing increasingly sophisticated mechanisms for exploiting local optimisation structure. Yet prior work has not directly compared local and global uses of lower-fidelity evaluations under the same sparse, high-dimensional budget.

This raises a fundamental question: how should lower-fidelity evaluations be exploited under sparse, high-dimensional budgets? We hypothesise that, in this regime, the principal value of lower-fidelity evaluations lies in guiding local optimisation structure rather than global surrogate refinement models. Global agreement in function value is not necessary for local directional usefulness. A lower-fidelity source may be unreliable for ranking distant candidates yet still preserve informative search directions near the incumbent. Figure~\ref{fig:forrester} illustrates this using the Forrester fidelity pair.

To investigate this hypothesis, we propose Structure-Aware Multi-Fidelity Bayesian Optimisation (SA-MFBO). This framework exploits local optimisation structure through adaptive directional search while preserving target-fidelity Bayesian optimisation (BO). We evaluate the proposed framework on 12 synthetic and real-world benchmarks spanning 1–180 dimensions to assess both optimisation performance and the proposed hypothesis. Our main contributions are as follows:

\begin{itemize}
\item We formulate an allocation perspective for MFBO by asking where to exploit lower-fidelity evaluations under sparse, high-dimensional budgets, and hypothesise that their primary value lies in guiding local optimisation structure rather than refining global surrogate refinement models.
\item We propose SA-MFBO, a framework that exploits local optimisation structure through adaptive directional search while preserving target-fidelity Bayesian optimisation.
\item Extensive experiments on 12 synthetic and real-world benchmarks spanning 1–180 dimensions demonstrate optimisation performance and provide empirical evidence consistent with the hypothesis.
\end{itemize}


\section{Related Work}

\subsection{Global Surrogate Refining Modelling in MFBO}

Existing surrogate-based MFBO methods predominantly use lower-fidelity observations to improve a global model of the target objective. The Kennedy--O'Hagan discrepancy formulation underlies co-kriging, recursive co-kriging, and nonlinear multi-fidelity models \citep{kennedy2000predicting,forrester2007multifidelity,
legratiet2014recursive,perdikaris2017nonlinear}. Multi-fidelity
acquisition functions extend criteria such as upper confidence bounds, knowledge gradient, expected improvement, and entropy search to select both an input and a fidelity \citep{kandasamy2016mfgpucb,kandasamy2017boca,
poloczek2017misokg,wu2019cfkg,huang2006sequential,
takeno2020mfmes}. Reliability methods retain this global allocation
strategy while rejecting unreliable proposals or severely biased
information sources \citep{toal2015considerations,mikkola2023rmfbo,
foumani2023costaware}. Input-dependent fidelity models likewise refine the global value model \citep{fan2024imfbo}.

Resource-allocation methods such as Hyperband, BOHB, and FABOLAS
also use inexpensive approximations to screen configurations or guide decisions across the search space
\citep{li2018hyperband,falkner2018bohb,klein2017fabolas}.

\subsection{High-Dimensional BO}

Under a fixed evaluation budget, observations become increasingly sparse relative to the dimensionality, making global comparisons between distant candidates challenging. High-dimensional BO addresses this problem by imposing additional structure through random embeddings \citep{wang2016rembo,letham2020alebo,papenmeier2022baxus},
sparsity assumptions \citep{eriksson2021saasbo}, and trust regions
\citep{eriksson2019turbo}. Recent studies show that suitably scaled standard GPs and Bayesian linear models can remain competitive in high dimensions \citep{hvarfner2024vanilla,xu2024standard,doumont2025westill}.

\subsection{Local Optimisation with Lower-Fidelity Information}

Existing studies show that lower-fidelity evaluations can support local optimisation structure, but they do not examine whether such evaluations should preferentially support local search rather than global surrogate refinement. In engineering design, trust-region and filter-SQP methods optimise a corrected lower-fidelity model \citep{alexandrov1998trust,march2012provably,elham2017multifidelity}, quasi-Newton methods use it in a directional search \citep{bryson2018multifidelity}, and surrogate-assisted methods screen candidates across fidelities \citep{yi2019online,yi2020multifidelity}. Simultaneous perturbation stochastic approximation (SPSA) estimates a $d$-dimensional gradient using two function evaluations, irrespective of dimension \citep{spall1992spsa,berahas2022theoretical}. Earlier work in multi-fidelity optimisation combines target-fidelity values with uncorrected lower-fidelity gradients \citep{balabanov2004multifidelity}. GIBO estimates a local gradient at the incumbent from GP-guided queries \citep{muller2021gibo}. CAGES selects the fidelity and query location that maximise information about the target gradient per unit cost
\citep{tang2024cages}, further supporting the view that lower-fidelity evaluations can inform local optimisation structure.

However, CAGES does not employ an explicit cross-fidelity discrepancy model or a dedicated calibration test, and its reported evaluation is limited to problems with $d \le 6$ against single-fidelity baselines. SA-MFBO differs from these methods in its allocation architecture: corrected lower-fidelity information is confined to a local search axis and candidate ranking, outside the GP used for value acquisition, and the method repeatedly chooses between this search and target-only BO.

\section{Problem Formulation}

Bold italic lowercase letters denote input vectors, upright bold letters denote matrices and stacked observations, and calligraphic letters denote sets and Gaussian processes.

Let $\cX\subset\R^d$ and let
$f=f^{(M)}:\cX\rightarrow\R$ denote the target-fidelity objective. We
seek

\begin{equation}
\vx^\star\in\operatorname*{arg\,max}_{\vx\in\cX}f(\vx).\label{eq:objective}
\end{equation}

The available fidelities are indexed by $m\in\{1,\dots,M\}$. A query at fidelity $m$ yields

\begin{equation}
y=f^{(m)}(\vx)+\varepsilon,
\label{eq:observation}
\end{equation}

where $\varepsilon$ is zero-mean and sub-Gaussian. The target fidelity has normalised cost $c_M=1$, while each lower fidelity has $c_m<1$ for $m<M$. The total budget $B$ is measured in
target-fidelity equivalents. For stochastic simulators, $f^{(m)}(\vx)$ denotes the expected output with respect to the simulator's internal randomness.

Following the additive discrepancy formulation of
\citet{kennedy2000predicting}, we define

\begin{equation}
\delta_m(\vx)=f^{(m)}(\vx)-f(\vx),\qquad m<M.
\label{eq:discrepancy}
\end{equation}

Thus, a lower-fidelity observation, corrected by an estimate of
$\delta_m$, yields an estimate of the target objective. SA-MFBO uses GP surrogates with posterior mean $\mu(\vx)$ and variance $s^2(\vx)$ under a zero-mean prior with kernel $k(\cdot,\cdot)$ and observation noise variance $\sigma^2$ \citep{shahriari2016taking}.

For the discrepancy-corrected directional estimate, we assume that
$f^{(m)}$ and $\delta_m$ are differentiable in the interior of
$\cX$ and have locally Lipschitz gradients.


\section{Method}

\subsection{Overview}

\begin{figure}[t]
\centering
\includegraphics[width=\linewidth]{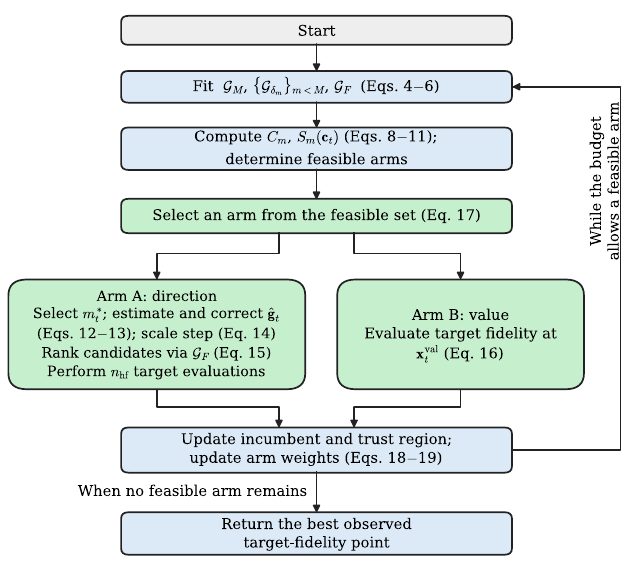}
\caption{Conceptual diagram of SA-MFBO. Lower-fidelity information is assigned to a screened, discrepancy-corrected direction mechanism, while the value mechanism performs target-fidelity trust-region optimisation. An adaptive portfolio selects one feasible mechanism in each round.}
\label{fig:diagram}
\end{figure}

SA-MFBO implements the allocation hypothesis through two complementary mechanisms. The direction mechanism uses screened, lower-fidelity evaluations to estimate a local optimisation structure near the incumbent. Because these directions may be biased or unreliable, a calibration-based screen first identifies the fidelities that pass the screening criterion, and a discrepancy model then corrects the resulting direction estimate. The value mechanism uses only target-fidelity observations for trust-region BO. An adaptive portfolio selects one feasible mechanism at each round based on past cost-normalised improvement. Thus, SA-MFBO exploits local lower-fidelity structure when useful while retaining target-fidelity BO when directional information is unavailable or unproductive. Figure~\ref{fig:diagram} illustrates the workflow, and Algorithm~\ref{alg:samfbo} summarises the procedure.

\subsection{Surrogate Layer}

Let
\[\cD_m=\left\{\left(\vx_i^{(m)},y_i^{(m)}\right)\right\}_{i=1}^{n_m}
\]
denote the observations at fidelity $m$, where $M$ is the target
fidelity. SA-MFBO maintains a target GP $\cG_M$, a discrepancy GP $\cG_{\delta_m}$ for each $m<M$, and a fused GP $\cG_F$ used solely for local candidate ranking.

The target GP is fitted to $\cD_M$. For each lower fidelity, the estimated discrepancy observations are formed as

\begin{equation}
\hat{\delta}_i^{(m)}=y_i^{(m)}-\mu_M\!\left(\vx_i^{(m)}\right),
\label{eq:deltasample}
\end{equation}

where $\mu_M$ is the posterior mean of $\cG_M$. A discrepancy GP
$\cG_{\delta_m}$ is fitted to these observations, yielding posterior mean $\mu_{\delta_m}$ and standard deviation $s_{\delta_m}$.

The corrected and fused datasets are
\begin{align}
\widetilde{\cD}_m&=\left\{\left(\vx_i^{(m)},y_i^{(m)}
-\mu_{\delta_m}\!\left(\vx_i^{(m)}\right)\right)\right\}_{i=1}^{n_m},
\label{eq:correcteddata}
\\
\cD_F&=\cD_M\cup\bigcup_{m<M}\widetilde{\cD}_m.
\label{eq:fuseddata}
\end{align}

The fused GP $\cG_F$ is fitted to $\cD_F$. Because corrected
lower-fidelity observations inherit discrepancy-estimation error,
$\cG_F$ is restricted to ranking local directional candidates. The
incumbent is defined using target-fidelity observations, and value
acquisition uses only $\cG_M$. Inputs are normalised to the unit cube, outputs are standardised, and GP hyperparameters are estimated via marginal-likelihood maximisation. Numerical fitting safeguards are reported in Appendix~E.

\subsection{Empirical Calibration Screen}

For each lower-fidelity level, define the standardised in-sample discrepancy residuals
\begin{equation}
r_i^{(m)}=\frac{\left|\hat{\delta}_i^{(m)}
-\mu_{\delta_m}\!\left(\vx_i^{(m)}\right)\right|
}{s_{\delta_m}\!\left(\vx_i^{(m)}\right)
},\qquad i=1,\dots,n_m,
\label{eq:residuals}
\end{equation}

and their empirical $(1-\alpha)$ quantile

\begin{equation}
\hat q_m=r_{(k_m)}^{(m)},\qquad
k_m=\min\!\left\{n_m,\left\lceil(n_m+1)(1-\alpha)\right\rceil\right\},
\label{eq:quantile}
\end{equation}

where $r_{(k)}^{(m)}$ denotes the $k$th order statistic and the index is capped at $n_m$, so the quantile is finite. The empirical calibration factor and local screen weight are
\begin{align}
C_m&=\min\!\left(1,\frac{Q_0}{\hat q_m}\right),
\label{eq:calfactor}
\\
S_m(\vx)&=C_m\max\!\left\{0,\,1-
\frac{s_{\delta_m}^{2}(\vx)}{s_0^{2}}\right\},
\label{eq:screenweight}
\end{align}

where $s_0^2$ is the prior variance of $\cG_{\delta_m}$ and
$C_m=1$ when $\hat q_m=0$. The factor $C_m$ determines which fidelities pass the screening criterion, while $S_m(\vx)$ scales the discrepancy correction according to local uncertainty.

At round $t$,
\begin{equation}
\begin{aligned}
\mathcal{E}_t&=\left\{m<M:C_m\geq C_{\min}\right\},\\
m_t^\ast&=\operatorname*{arg\,max}_{m\in\mathcal{E}_t}S_m(\vc_t).
\end{aligned}
\label{eq:fidelityselection}
\end{equation}

If $\mathcal{E}_t=\varnothing$, the direction mechanism is unavailable. Because the residuals are computed on the conditioning observations, the deployed quantity is an empirical screening statistic and does not inherit the finite-sample guarantee of split conformal prediction.

\subsection{Direction Mechanism}

Let $\vc_t$ be the best target-fidelity point observed before round $t$. For the selected fidelity $m_t^\ast$, draw $k$ independent Rademacher vectors $\vdelta_j\in\{-1,+1\}^{d}$, then evaluate the symmetric perturbations $\vc_t\pm\mu_t\vdelta_j$, scaled uniformly when required to remain inside the domain. 
The SPSA estimate is
\begin{equation}
\hat{\vg}_{\mathrm{lo},t} = \frac{1}{k}\sum_{j=1}^{k}\frac{
y^{(m_t^\ast)}\!\left(\vc_t+\mu_t\vdelta_j\right)
-y^{(m_t^\ast)}\!\left(\vc_t-\mu_t\vdelta_j\right)}{2\mu_t
}\vdelta_j.
\label{eq:spsa}
\end{equation}

This estimate requires $2k$ lower-fidelity evaluations, independently of $d$. Since $\nabla f=\nabla f^{(m_t^\ast)}-\nabla\delta_{m_t^\ast}$, the corrected direction is

\begin{equation}
\hat{\vg}_t=\hat{\vg}_{\mathrm{lo},t}-S_{m_t^\ast}(\vc_t)
\nabla\mu_{\delta_{m_t^\ast}}(\vc_t),
\label{eq:corrected}
\end{equation}

where the discrepancy gradient is computed analytically from the GP posterior mean, and the screen weight reduces the correction when the discrepancy model is locally uncertain. The probe radius and search interval use the safeguarded Barzilai--Borwein estimate.

\begin{equation}
\vs_t =\vc_t-\vc_{t-1},\qquad
\vz_t=\hat{\vg}_t-\hat{\vg}_{t-1},
\qquad
\beta_t=\frac{\left|\vs_t^\top\vz_t\right|
}{\vz_t^\top\vz_t
}.
\label{eq:bb}
\end{equation}

If $\vz_t^\top\vz_t$ falls below a numerical tolerance, the previous
valid scale is retained. Fixed clipped mappings convert $\beta_t$ into the SPSA perturbation radius and the directional search interval. Their definitions and bounds are provided in Appendix~E and remain unchanged across experiments.

For a finite step grid
$\mathcal{U}_t\subset[t_{\min,t},t_{\max,t}]$ the ray candidates are

\begin{equation}
\mathcal{R}_t =\left\{\vc_t+u\frac{\hat{\vg}_t}{\lVert\hat{\vg}_t\rVert}:u\in\mathcal{U}_t\right\}.
\label{eq:searchray}
\end{equation}

The posterior mean of $\cG_F$ ranks the candidates, and the top
$n_{\mathrm{hf}}$ are evaluated at the target fidelity.

\subsection{Value Mechanism}

When the value mechanism is selected, SA-MFBO performs a single
target-fidelity query by maximising the expected improvement
\citep{jones1998efficient}, implemented via the numerically stable LogEI formulation of \citet{ament2023logei}:

\begin{equation}
\vx_t^{\mathrm{val}}=\operatorname*{arg\,max}_{\vx\in\cT_t}
\E_{f\sim\cG_M}\left[\max\left(f(\vx)-f(\vc_t),0\right)\right].
\label{eq:ei}
\end{equation}

The trust region is initialised as $\cT_0=\cX$. Following
\citet{eriksson2019turbo}, its side length is halved after
$\tau_{\mathrm{fail}}$ consecutive failures and doubled after
$\tau_{\mathrm{succ}}$ consecutive successes.

\subsection{Adaptive Portfolio}

The portfolio allocates each round between the direction mechanism (arm $A$) and the value mechanism (arm $B$). With weights
$w_{t,A}$ and $w_{t,B}$ initialised to zero, the selection probabilities are

\begin{equation}
p_{t,A}=(1-\gamma)\frac{e^{w_{t,A}}}{e^{w_{t,A}}+e^{w_{t,B}}
}+\frac{\gamma}{2},\qquad p_{t,B}=1-p_{t,A}.
\label{eq:exp3prob}
\end{equation}

If the selected arm changes the incumbent from $\vc_t$ to $\vc_{t+1}$, then define

\begin{equation}
I_t=\max\left\{f(\vc_{t+1})-f(\vc_t),0\right\}.
\label{eq:improvement}
\end{equation}

For round cost $C_t$, the cost-normalised reward and the importance-weighted update are

\begin{equation}
\begin{aligned}
r_t&=\frac{I_t/\max_{s\leq t} I_s}{C_t/c_{\min}},
\\
w_{t+1,a}&=w_{t,a}+\eta\frac{r_t\,\mathbf{1}\{a_t=a\}}{p_{t,a}
},
\qquad a\in\{A,B\}.
\end{aligned}
\label{eq:reward}
\end{equation}

Here, $c_{\min}$ is the minimum feasible per-round cost, $a_t$ is the selected arm, and $p_{t, a}$ is its selection probability. Before the first improvement, $r_t=0$; thereafter, $r_t\in[0,1]$. The portfolio uses an EXP3-style importance-weighted update \citep{auer2002nonstochastic}.

Arm $A$ is unavailable when the dimension is below the activation threshold, when $\mathcal{E}_t=\varnothing$, or when its budget share is exhausted. The first eligible directional round is assigned to arm $A$, whereas the first round after a trust-region restart is assigned to arm $B$. The method terminates when the remaining budget cannot support a feasible query, returning the best observed target-fidelity point.


\begin{algorithm}[t]
\caption{SA-MFBO}
\label{alg:samfbo}
\begin{algorithmic}[1]
\REQUIRE Budget $B$; fidelities $\{f^{(m)},c_m\}_{m=1}^{M}$;
screen, direction, portfolio, and trust-region parameters
\ENSURE Best observed target-fidelity point
\STATE Initialise all fidelities with a shared space-filling design;
set $w_{0,A}=w_{0,B}=0$ and $\cT_0=\cX$.
\WHILE{the remaining budget permits a feasible query}
\STATE Fit the target, discrepancy, and fused models.
\STATE Compute $\mathcal{E}_t$ and $m_t^\ast$ using
Eqs.~\eqref{eq:calfactor}--\eqref{eq:fidelityselection}.
\STATE Determine the feasible arms and apply the directional and
restart safeguards.
\STATE Select a feasible arm using Eq.~\eqref{eq:exp3prob}.
\IF{the direction arm $A$ is selected}
\STATE Estimate and correct the lower-fidelity direction using
Eqs.~\eqref{eq:spsa} and~\eqref{eq:corrected}.
\STATE Generate and rank local candidates using $\cG_F$; perform
$n_{\mathrm{hf}}$ target-fidelity evaluations.
\ELSE
\STATE Evaluate the target fidelity at
$\vx_t^{\mathrm{val}}$ from Eq.~\eqref{eq:ei}.
\ENDIF
\STATE Update the incumbent, trust region, and portfolio using
Eq.~\eqref{eq:reward}.
\ENDWHILE
\STATE \textbf{return} the best observed target-fidelity point.
\end{algorithmic}
\end{algorithm}

\paragraph{Configuration.}
A single SA-MFBO configuration is fixed before evaluation and used
unchanged across all benchmarks, dimensions, seeds, and fidelity
regimes; no benchmark-specific tuning is performed. We use
$\alpha=0.1$, $Q_0=2$, and $C_{\min}=0.3$ for screening, and
$k=3$, $\mu_{\mathrm{base}}=0.1$, and $n_{\mathrm{hf}}=3$ for
directional search. The Barzilai--Borwein scale is clipped to
$[0.2,5]$ \citep{barzilai1988two}. The direction mechanism is activated for $d\geq15$, and the portfolio uses $\eta=0.8$ and $\gamma=0.25$. The value mechanism uses $L_0=0.8$, $\tau_{\mathrm{succ}}=3$, and $\tau_{\mathrm{fail}}= \max\{4,\min(\lfloor d/2\rfloor,10)\}$, following the TuRBO trust-region design \citep{eriksson2019turbo}.


\section{Experimental Setup}

\paragraph{Benchmarks.}
We evaluate on $12$ synthetic and real-world benchmarks spanning
$1$ to $180$ dimensions (Table~\ref{tab:benchchar}). Panel~A contains problems with $d<15$, for which the direction mechanism is disabled, while Panel~B contains problems with $d\geq15$, for which both allocation mechanisms are available. Borehole has no intermediate fidelity and is evaluated only in the two-level regime. The shifted and rotated Rastrigin problems pose challenging cases for directional search due to their highly multimodal landscapes. Complete benchmark definitions are provided in Appendix~B.

\begin{table}[t]
\centering
{\small
\setlength{\tabcolsep}{1.5pt}
\begin{tabular}{@{}l@{\hspace{4pt}}c@{\hspace{4pt}}c
@{\hspace{4pt}}>{\centering\arraybackslash}p{1.95cm}
@{\hspace{4pt}}c@{\hspace{4pt}}c@{}}
\toprule
Benchmark & $d$ & Regime & Discrepancy & Modality & Structure \\
\midrule
\multicolumn{6}{@{}l}{\emph{Panel A}} \\
Forrester & 1 & 2, 3 & AVT-331 & multimodal & --- \\
Hartmann & 6 & 2, 3 & coeff.\ perturb. & multimodal & non-sep. \\
Borehole & 8 & 2 & modi.\ coeff. & unimodal & non-sep. \\
XGBoost-12 & 12 & 2, 3 & boosting-resource fraction & --- & --- \\
\midrule
\multicolumn{6}{@{}l}{\emph{Panel B}} \\
XGBoost-20 & 20 & 2, 3 & subsample $+$ rounds, cost $f^2$ & --- & --- \\
Rosenbrock & 20 & 2, 3 & resol.\ error & valley & non-sep. \\
Rastrigin-SR & 20 & 2, 3 & shift $+$ resol.\ error & multimodal & rotated \\
MFB7-50 & 50 & 2, 3 & region-dependent amp. & multimodal & non-sep. \\
Rastrigin-SR & 50 & 2, 3 & shift $+$ resol.\ error & multimodal & rotated \\
Rosenbrock & 100 & 2, 3 & resol.\ error & valley & non-sep. \\
Rastrigin-SR & 100 & 2, 3 & shift $+$ resol.\ error & multimodal & rotated \\
Lasso-DNA & 180 & 2, 3 & solver tolerance & --- & --- \\
\bottomrule
\end{tabular}
}
\caption{Benchmark characteristics and fidelity regimes. Costs are $0.1$, $\sqrt{0.1}$, and $1$ for the lower, intermediate, and target fidelities, respectively. Modality and structure refer to the target objective; ``---'' denotes an uncharacterised or non-applicable property. Abbreviations: non-sep.\ = non-separable; coeff.\ perturb.\ = coefficient perturbation; modi.\ coeff.\ = modified coefficients; resol.\ = resolution; amp.\ = amplitude.}
\label{tab:benchchar}
\end{table}

\paragraph{Protocol.}
The two-level regime uses the lower and target fidelities, while the three-level regime also includes the intermediate fidelity. Budgets, including initialisation, are $80$ for $d\leq12$, $120$ for $15\leq d\leq30$, and $150$ for $d\geq50$, measured in target-fidelity equivalents. For each seed, all methods use the same Sobol initial design. Single-fidelity methods evaluate the design at the target fidelity, whereas multi-fidelity methods use a predefined allocation across fidelities. Each method and benchmark combination is run with ten independent seeds. We report the absolute error of the best observed target-fidelity value. Paired two-sided Wilcoxon tests use Holm correction within each baseline and fidelity regime, while overall ranks use the Friedman test followed by the Nemenyi procedure \citep{holm1979simple,demsar2006statistical}. Implementations use BoTorch and GPyTorch \citep{balandat2020botorch,gardner2018gpytorch}. 

\begin{table}[t]
\centering
{\small
\setlength{\tabcolsep}{4pt}
\begin{tabular}{@{}lccc@{}}
\toprule
Method & Acquisition function & Library & Year \\
\midrule
SF-MES & MES & BoTorch & 2017 \\
MF-MES & cost-aware MES & BoTorch & 2020 \\
rMFBO & MF-MES $+$ guard & BoTorch & 2023 \\
CAGES & grad.-entropy & BoTorch/GPyTorch & 2024 \\
\midrule
SA-MFBO & LogEI $+$ SPSA (TR) & BoTorch/GPyTorch & --- \\
\bottomrule
\end{tabular}
}
\caption{Methods used in the main comparison. TR: trust region.}
\label{tab:baselines}
\end{table}

\paragraph{Baselines.}
The four baselines distinguish between global and local uses of lower-fidelity information (Table~\ref{tab:baselines}). The SF-MES \citep{wang2017mes} and MF-MES \citep{takeno2020mfmes} pairs isolate the effect of allocating lower-fidelity evaluations to global surrogate refinement within the same acquisition family. The rMFBO \citep{mikkola2023rmfbo} tests whether reliability safeguards improve this global strategy, while CAGES \citep{tang2024cages} is the closest local comparator, as it acquires information about the target gradient. All methods use matched initialisations, budgets, and cost accounting. Multi-fidelity knowledge-gradient methods are excluded due to their acquisition-optimisation cost at the dimensions considered \citep{poloczek2017misokg,wu2019cfkg}. Additional single-fidelity and control baselines are reported in Appendix~D.


\section{Results and Discussion}
\label{sec:results}

\begin{table}[t]
\centering
\small
\setlength{\tabcolsep}{1.2pt}
\begin{tabular}{@{}lrccccc@{}}
\toprule
Benchmark & $d$ & SF-MES & MF-MES & rMFBO & CAGES & SA-MFBO \\
\midrule
Forrester    & 1   & 0.003 & 0.006 & \textbf{0.002} & 0.091 & 0.006 \\
Hartmann     & 6   & 0.135   & 0.108   & 0.140   & 0.066 & \textbf{0.053} \\
Borehole     & 8   & 7.17    & 10.1    & 6.33    & 4.68   & \textbf{0.006} \\
XGBoost      & 12  & 0.006 & 0.016  & 0.005 & 0.007 & \textbf{0.005} \\
\midrule
XGBoost      & 20  & 0.024  & 0.049  & \textbf{0.020}  & 0.026  & 0.023  \\
Rosenbrock   & 20  & 196     & 4140    & 241     & \textbf{36.2}    & 356     \\
Rastrigin-SR & 20  & 5.77    & 8.48    & 6.90    & \textbf{1.63}    & 1.67    \\
Rastrigin-SR & 50  & 30.9    & 42.9    & 32.7    & \textbf{13.2}    & 16.8    \\
MFB7-50      & 50  & 45.1    & 59.5    & 44.0    & 51.4    & \textbf{43.4}    \\
Rosenbrock   & 100 & 25700   & 36200   & 25200   & 2000    & \textbf{1880}    \\
Rastrigin-SR & 100 & 76.3    & 92.5    & 76.0    & \textbf{49.8}    & 55.9    \\
Lasso-DNA    & 180 & 5.9e-4 & 4.0e-2 & 3.9e-4 & 3.9e-2 & \textbf{2.4e-4}  \\
\midrule
Mean rank & & 2.67 & 4.50 & 3.00 & 2.58 & \textbf{2.25} \\
\bottomrule
\end{tabular}
\caption{Final absolute error in the two-level regime, reported as the median across ten seeds. Bold values indicate the lowest median error for each benchmark; the final row reports the mean rank across benchmarks.}
\label{tab:main2}
\end{table}

\begin{table}[t]
\centering
\small
\setlength{\tabcolsep}{1.2pt}
\begin{tabular}{@{}lrccccc@{}}
\toprule
Benchmark & $d$ & SF-MES & MF-MES & rMFBO & CAGES & SA-MFBO \\
\midrule
Forrester    & 1   & 0.003 & 0.005 & \textbf{0.0028} & 0.042 & 0.003 \\
Hartmann     & 6   & 0.128   & 0.0637  & 0.139   & 0.0639 & \textbf{0.005} \\
XGBoost      & 12  & 0.006 & 0.014  & 0.007 & 0.004 & \textbf{0.0026} \\
\midrule
XGBoost      & 20  & 0.024  & 0.053  & 0.024  & \textbf{0.023}  & 0.026  \\
Rosenbrock   & 20  & 196     & 476     & 239     & \textbf{32.6}    & 256     \\
Rastrigin-SR & 20  & 5.77    & 8.21    & 10.0    & \textbf{1.73}    & 3.35    \\
Rastrigin-SR & 50  & 30.9    & 44.9    & 30.2    & \textbf{11.6}    & 18.0    \\
MFB7-50      & 50  & 45.1    & 62.3    & 44.6    & 51.6    & \textbf{40.5}    \\
Rosenbrock   & 100 & 25700   & 35100   & 24100   & 1780    & \textbf{1700}    \\
Rastrigin-SR & 100 & 76.3    & 91.0    & 72.6    & \textbf{43.7}    & 58.8    \\
Lasso-DNA    & 180 & 5.9e-4  & 4.07e-2 & \textbf{2.19e-4} & 4.02e-2 & 5.59e-3 \\
\midrule
Mean rank & & 3.00 & 4.55 & 2.91 & 2.45 & \textbf{2.09} \\
\bottomrule
\end{tabular}
\caption{Three-level regime, with the same layout as Table~\ref{tab:main2}.
The borehole has no intermediate fidelity and is omitted.}
\label{tab:main3}
\end{table}

\paragraph{Overall Optimisation Performance.}
The allocation hypothesis predicts that methods assigning lower-fidelity evaluations to local optimisation structure should outperform those using them primarily for global surrogate refinement, particularly as dimensionality increases. Tables~\ref{tab:main2}--\ref{tab:main3} evaluate this prediction across the two fidelity regimes. 

Across $92$ baseline comparisons, comprising four baselines evaluated
on $12$ two-level and $11$ three-level benchmark settings
$\bigl(4\times(12+11)=92\bigr)$, SA-MFBO achieves a lower median final
error in $69$ cases ($75\%$). Across all comparisons, $46$ differences
remain significant after Holm correction, with $40$ favouring
SA-MFBO and $6$ favouring a baseline. SA-MFBO also achieves the best overall mean rank in both regimes, with ranks of $2.25$ and $2.09$. These results establish the overall competitiveness of SA-MFBO and are consistent with the proposed local-versus-global allocation hypothesis.

Comparisons with global MFBO methods are the most relevant to the allocation hypothesis. SA-MFBO outperforms MF-MES in $22$ of $23$ settings and rMFBO in $15$, with the strongest gains on the $50\leq d\leq100$ synthetic benchmarks, where it attains a mean rank of 1.50 in both regimes. These results suggest that improving the reliability of global surrogate refinement alone is insufficient to recover the benefit of exploiting local optimisation structure.

\begin{figure}[t]
\centering
\includegraphics[width=\linewidth]{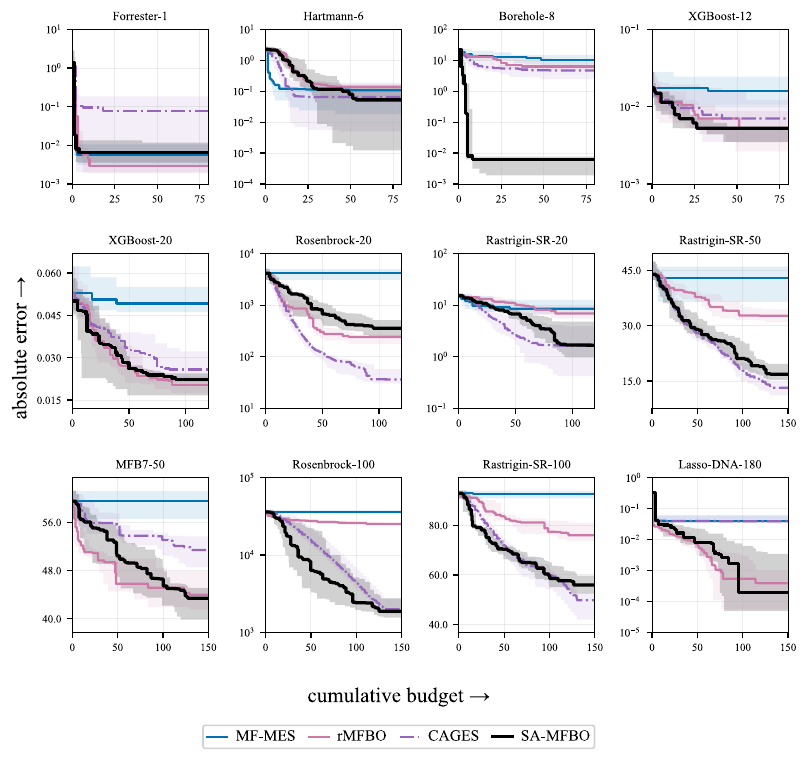}
\caption{Two-level convergence of the median absolute error, with
$95\%$ bootstrap bands.}
\label{fig:conv2}
\end{figure}

Figure~\ref{fig:conv2} examines whether the final-budget advantage reflects sustained optimisation behaviour rather than isolated late improvements. On several benchmarks, SA-MFBO establishes and maintains its advantage before the budget is exhausted, indicating that the observed performance gains are systematic rather than driven by isolated late-stage improvements.

\paragraph{Local versus Global Allocation.}

\begin{figure}[t]
\centering
\includegraphics[width=\linewidth]{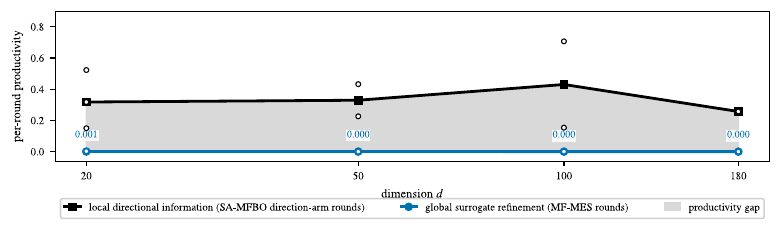}
\caption{Raw incumbent-improvement rates per round for the SA-MFBO
direction mechanism and MF-MES. Open markers denote individual
benchmarks, and connecting lines denote medians. The comparison is descriptive, as round compositions differ.}
\label{fig:infotradeoff}
\end{figure}

To examine whether SA-MFBO's performance advantage is associated with its proposed allocation mechanism, we compare the productivity of direction-mechanism rounds with MF-MES rounds (Figure~\ref{fig:infotradeoff}). Because the round compositions differ, this comparison is descriptive and not a cost-normalised test: a direction round includes three target evaluations, whereas many MF-MES rounds make no target-fidelity query.

Direction-mechanism rounds achieve higher raw improvement rates than MF-MES rounds across the evaluated benchmarks. Since MF-MES rarely selects the target fidelity, most lower-fidelity evaluations are allocated to global surrogate refinement. These rates describe round-level behaviour and are not a matched comparison of local and global allocation.

\begin{figure}[t]
\centering
\includegraphics[width=\linewidth]{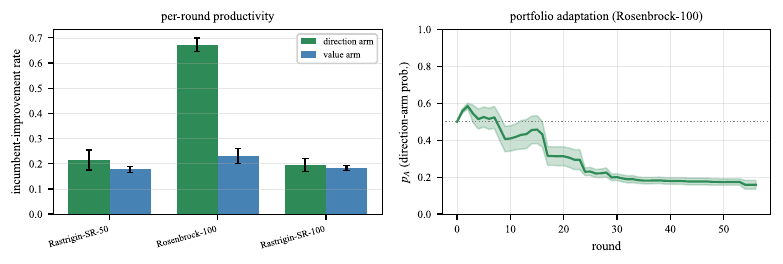}
\caption{Incumbent-improvement rates of the direction and value
mechanisms on three high-dimensional benchmarks chosen to contrast
multimodal and curved-valley landscapes (left), and mean direction-arm probability $p_A$ over ten
Rosenbrock-100 runs (right, two-level regime).}
\label{fig:mechanism}
\end{figure}

\paragraph{Adaptive Portfolio Behaviour.}
Figure~\ref{fig:mechanism} examines whether the portfolio allocates budget to the more productive mechanism over the course of optimisation. On Rosenbrock-100, the direction arm improves the incumbent in $0.67$ of its rounds, compared with $0.23$ for the value arm. Accordingly, the portfolio assigns greater probability to the direction arm while this difference persists. As directional improvements become less frequent, the probability shifts towards the value arm. These observations show that the portfolio adaptively allocates budget to the more productive mechanism, allowing lower-fidelity directions to complement rather than replace target-fidelity value search.

\paragraph{Comparison with CAGES.}

CAGES achieves a lower median error than SA-MFBO in $9$ of its $23$ direct comparisons, with $5$ significant differences after Holm correction. Eight of these cases occur on Rosenbrock-20 or the Rastrigin-SR family, with the remaining case on three-level XGBoost-20, suggesting that detailed gradient acquisition can be advantageous in curved valleys and highly multimodal landscapes.

These results refine the local allocation hypothesis by distinguishing between two local strategies rather than local and global allocation. CAGES favours detailed gradient acquisition, whereas SA-MFBO uses inexpensive SPSA directions with calibration screening and discrepancy correction. SA-MFBO achieves a lower median error in the remaining $14$ comparisons and performs best on MFB7-50 in both regimes, suggesting that lightweight local directions can be more effective when combined with screening and correction under varying cross-fidelity bias.

\paragraph{Effect of an Intermediate Fidelity.}
Comparing Tables~\ref{tab:main2} and~\ref{tab:main3} shows that the benefit of an intermediate fidelity is benchmark-dependent. For SA-MFBO, the median error decreases from $0.053$ to $0.005$ on Hartmann-6 and from $1880$ to $1700$ on Rosenbrock-100, but increases from $2.4\times10^{-4}$ to $5.59\times10^{-3}$ on Lasso-DNA-180. Under a fixed budget, introducing an intermediate fidelity requires allocating evaluations to an additional source while fitting an extra discrepancy model. Consequently, an intermediate fidelity improves performance only when its information value outweighs these additional costs. On Lasso-DNA-180, where the dimension is high relative to the available observations, the increased discrepancy-modelling burden is consistent with the observed degradation.

\begin{figure}[t]
\centering
\includegraphics[width=\linewidth]{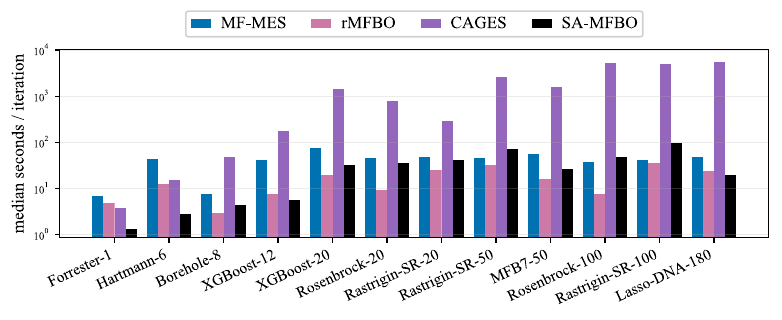}
\caption{Mean per-round wall-clock time of the multi-fidelity methods in the two-level regime.}
\label{fig:clocktime}
\end{figure}

\paragraph{Computational Efficiency.}
Figure~\ref{fig:clocktime} reports the mean per-round computational cost for the multi-fidelity methods. CAGES performs $\lceil d/2\rceil$ information queries per gradient step, causing its cost to increase sharply with dimension and reach an average of $1907$ seconds per iteration. In contrast, SA-MFBO uses only $2k=6$ lower-fidelity SPSA probes per direction estimate, irrespective of $d$, requiring $32$ seconds per iteration. Among the value-centric baselines, rMFBO is the least expensive at $16$ seconds, whereas MF-MES requires $41$ seconds.

Taken together, these results are consistent with exploiting lower-fidelity evaluations through local optimisation structure rather than global surrogate refinement.

\section{Conclusion}

Under sparse, high-dimensional budgets, our results are consistent with the hypothesis that lower-fidelity evaluations are more effective for recovering local optimisation structure than for refining global surrogate models. Consistent with this perspective, SA-MFBO achieves a lower median error in $75\%$ of the 92 baseline comparisons and attains the best overall mean rank in both fidelity regimes. The mechanism-level analysis shows that directional rounds remain productive across the active dimensions, while the adaptive portfolio retains target-fidelity value search when local directions become less useful. Future work could develop predictive allocation rules or implement SA-MFBO in large-scale transport simulation calibration.

\bibliography{references}

\begin{thebibliography}{53}
\providecommand{\natexlab}[1]{#1}

\bibitem[{Alexandrov et~al.(1998)Alexandrov, Dennis, Lewis, and Torczon}]{alexandrov1998trust}
Alexandrov, N.~M.; Dennis, J.~E., Jr.; Lewis, R.~M.; and Torczon, V. 1998.
\newblock A Trust-Region Framework for Managing the Use of Approximation Models in Optimization.
\newblock \emph{Structural Optimization}, 15(1): 16--23.

\bibitem[{Ament et~al.(2023)Ament, Daulton, Eriksson, Balandat, and Bakshy}]{ament2023logei}
Ament, S.; Daulton, S.; Eriksson, D.; Balandat, M.; and Bakshy, E. 2023.
\newblock Unexpected Improvements to Expected Improvement for {Bayesian} Optimization.
\newblock In \emph{Advances in Neural Information Processing Systems}, volume~36, 20577--20612.

\bibitem[{Auer et~al.(2002)Auer, Cesa-Bianchi, Freund, and Schapire}]{auer2002nonstochastic}
Auer, P.; Cesa-Bianchi, N.; Freund, Y.; and Schapire, R.~E. 2002.
\newblock The Nonstochastic Multiarmed Bandit Problem.
\newblock \emph{SIAM Journal on Computing}, 32(1): 48--77.

\bibitem[{Balabanov and Venter(2004)}]{balabanov2004multifidelity}
Balabanov, V.~O.; and Venter, G. 2004.
\newblock Multi-Fidelity Optimization with High-Fidelity Analysis and Low-Fidelity Gradients.
\newblock In \emph{10th AIAA/ISSMO Multidisciplinary Analysis and Optimization Conference}.
\newblock AIAA Paper 2004-4459.

\bibitem[{Balandat et~al.(2020)Balandat, Karrer, Jiang, Daulton, Letham, Wilson, and Bakshy}]{balandat2020botorch}
Balandat, M.; Karrer, B.; Jiang, D.~R.; Daulton, S.; Letham, B.; Wilson, A.~G.; and Bakshy, E. 2020.
\newblock {BoTorch}: A Framework for Efficient Monte-Carlo {Bayesian} Optimization.
\newblock In \emph{Advances in Neural Information Processing Systems}, volume~33, 21524--21538.

\bibitem[{Barzilai and Borwein(1988)}]{barzilai1988two}
Barzilai, J.; and Borwein, J.~M. 1988.
\newblock Two-Point Step Size Gradient Methods.
\newblock \emph{IMA Journal of Numerical Analysis}, 8(1): 141--148.

\bibitem[{Berahas et~al.(2022)Berahas, Cao, Choromanski, and Scheinberg}]{berahas2022theoretical}
Berahas, A.~S.; Cao, L.; Choromanski, K.; and Scheinberg, K. 2022.
\newblock A Theoretical and Empirical Comparison of Gradient Approximations in Derivative-Free Optimization.
\newblock \emph{Foundations of Computational Mathematics}, 22(2): 507--560.

\bibitem[{Bergstra and Bengio(2012)}]{bergstra2012random}
Bergstra, J.; and Bengio, Y. 2012.
\newblock Random Search for Hyper-Parameter Optimization.
\newblock \emph{Journal of Machine Learning Research}, 13: 281--305.

\bibitem[{Bryson and Rumpfkeil(2018)}]{bryson2018multifidelity}
Bryson, D.~E.; and Rumpfkeil, M.~P. 2018.
\newblock Multifidelity Quasi-{N}ewton Method for Design Optimization.
\newblock \emph{AIAA Journal}, 56(10): 4074--4086.

\bibitem[{Dem{\v{s}}ar(2006)}]{demsar2006statistical}
Dem{\v{s}}ar, J. 2006.
\newblock Statistical Comparisons of Classifiers over Multiple Data Sets.
\newblock \emph{Journal of Machine Learning Research}, 7: 1--30.

\bibitem[{Doumont et~al.(2025)Doumont, Fan, Maus, Gardner, Moss, and Pleiss}]{doumont2025westill}
Doumont, C.; Fan, D.; Maus, N.; Gardner, J.~R.; Moss, H.; and Pleiss, G. 2025.
\newblock We Still Don't Understand High-Dimensional {Bayesian} Optimization.
\newblock arXiv:2512.00170.

\bibitem[{Elham and van Tooren(2017)}]{elham2017multifidelity}
Elham, A.; and van Tooren, M. J.~L. 2017.
\newblock Multi-Fidelity Wing Aerostructural Optimization Using a Trust Region Filter-{SQP} Algorithm.
\newblock \emph{Structural and Multidisciplinary Optimization}, 55(5): 1773--1786.

\bibitem[{Eriksson and Jankowiak(2021)}]{eriksson2021saasbo}
Eriksson, D.; and Jankowiak, M. 2021.
\newblock High-Dimensional {Bayesian} Optimization with Sparse Axis-Aligned Subspaces.
\newblock In \emph{Proceedings of the 37th Conference on Uncertainty in Artificial Intelligence}, volume 161 of \emph{Proceedings of Machine Learning Research}, 493--503. PMLR.

\bibitem[{Eriksson et~al.(2019)Eriksson, Pearce, Gardner, Turner, and Poloczek}]{eriksson2019turbo}
Eriksson, D.; Pearce, M.; Gardner, J.~R.; Turner, R.~D.; and Poloczek, M. 2019.
\newblock Scalable Global Optimization via Local {Bayesian} Optimization.
\newblock In \emph{Advances in Neural Information Processing Systems}, volume~32.

\bibitem[{Falkner, Klein, and Hutter(2018)}]{falkner2018bohb}
Falkner, S.; Klein, A.; and Hutter, F. 2018.
\newblock {BOHB}: Robust and Efficient Hyperparameter Optimization at Scale.
\newblock In \emph{Proceedings of the 35th International Conference on Machine Learning}, volume~80 of \emph{Proceedings of Machine Learning Research}, 1437--1446. PMLR.

\bibitem[{Fan et~al.(2024)Fan, Yoon, Dougherty, Urban, Alexander, Arr{\'o}yave, and Qian}]{fan2024imfbo}
Fan, M.; Yoon, B.-J.; Dougherty, E.; Urban, N.; Alexander, F.; Arr{\'o}yave, R.; and Qian, X. 2024.
\newblock Multi-Fidelity {B}ayesian Optimization with Multiple Information Sources of Input-Dependent Fidelity.
\newblock In \emph{Proceedings of the Fortieth Conference on Uncertainty in Artificial Intelligence}, volume 244 of \emph{Proceedings of Machine Learning Research}, 1271--1293. PMLR.

\bibitem[{Forrester, S{\'o}bester, and Keane(2007)}]{forrester2007multifidelity}
Forrester, A. I.~J.; S{\'o}bester, A.; and Keane, A.~J. 2007.
\newblock Multi-Fidelity Optimization via Surrogate Modelling.
\newblock \emph{Proceedings of the Royal Society A: Mathematical, Physical and Engineering Sciences}, 463(2088): 3251--3269.

\bibitem[{Forrester, S{\'o}bester, and Keane(2008)}]{forrester2008engineering}
Forrester, A. I.~J.; S{\'o}bester, A.; and Keane, A.~J. 2008.
\newblock \emph{Engineering Design via Surrogate Modelling: A Practical Guide}.
\newblock Wiley.

\bibitem[{Foumani et~al.(2023)Foumani, Shishehbor, Yousefpour, and Bostanabad}]{foumani2023costaware}
Foumani, Z.~Z.; Shishehbor, M.; Yousefpour, A.; and Bostanabad, R. 2023.
\newblock Multi-Fidelity Cost-Aware {Bayesian} Optimization.
\newblock \emph{Computer Methods in Applied Mechanics and Engineering}, 407: 115937.

\bibitem[{Gardner et~al.(2018)Gardner, Pleiss, Bindel, Weinberger, and Wilson}]{gardner2018gpytorch}
Gardner, J.~R.; Pleiss, G.; Bindel, D.; Weinberger, K.~Q.; and Wilson, A.~G. 2018.
\newblock {GPyTorch}: Blackbox Matrix-Matrix {Gaussian} Process Inference with {GPU} Acceleration.
\newblock In \emph{Advances in Neural Information Processing Systems}, volume~31.

\bibitem[{Hansen and Ostermeier(2001)}]{hansen2001cmaes}
Hansen, N.; and Ostermeier, A. 2001.
\newblock Completely Derandomized Self-Adaptation in Evolution Strategies.
\newblock \emph{Evolutionary Computation}, 9(2): 159--195.

\bibitem[{Holm(1979)}]{holm1979simple}
Holm, S. 1979.
\newblock A Simple Sequentially Rejective Multiple Test Procedure.
\newblock \emph{Scandinavian Journal of Statistics}, 6(2): 65--70.

\bibitem[{Huang et~al.(2006)Huang, Allen, Notz, and Miller}]{huang2006sequential}
Huang, D.; Allen, T.~T.; Notz, W.~I.; and Miller, R.~A. 2006.
\newblock Sequential Kriging Optimization Using Multiple-Fidelity Evaluations.
\newblock \emph{Structural and Multidisciplinary Optimization}, 32(5): 369--382.

\bibitem[{Hvarfner, Hellsten, and Nardi(2024)}]{hvarfner2024vanilla}
Hvarfner, C.; Hellsten, E.~O.; and Nardi, L. 2024.
\newblock Vanilla {Bayesian} Optimization Performs Great in High Dimensions.
\newblock In \emph{Proceedings of the 41st International Conference on Machine Learning}, volume 235 of \emph{Proceedings of Machine Learning Research}, 20793--20817. PMLR.

\bibitem[{Jones, Schonlau, and Welch(1998)}]{jones1998efficient}
Jones, D.~R.; Schonlau, M.; and Welch, W.~J. 1998.
\newblock Efficient Global Optimization of Expensive Black-Box Functions.
\newblock \emph{Journal of Global Optimization}, 13(4): 455--492.

\bibitem[{Kandasamy et~al.(2016)Kandasamy, Dasarathy, Oliva, Schneider, and P{\'o}czos}]{kandasamy2016mfgpucb}
Kandasamy, K.; Dasarathy, G.; Oliva, J.~B.; Schneider, J.; and P{\'o}czos, B. 2016.
\newblock {Gaussian} Process Bandit Optimisation with Multi-Fidelity Evaluations.
\newblock In \emph{Advances in Neural Information Processing Systems}, volume~29.

\bibitem[{Kandasamy et~al.(2017)Kandasamy, Dasarathy, Schneider, and P{\'o}czos}]{kandasamy2017boca}
Kandasamy, K.; Dasarathy, G.; Schneider, J.; and P{\'o}czos, B. 2017.
\newblock Multi-Fidelity {Bayesian} Optimisation with Continuous Approximations.
\newblock In \emph{Proceedings of the 34th International Conference on Machine Learning}, volume~70 of \emph{Proceedings of Machine Learning Research}, 1799--1808. PMLR.

\bibitem[{Kennedy and O'Hagan(2000)}]{kennedy2000predicting}
Kennedy, M.~C.; and O'Hagan, A. 2000.
\newblock Predicting the Output from a Complex Computer Code When Fast Approximations Are Available.
\newblock \emph{Biometrika}, 87(1): 1--13.

\bibitem[{Klein et~al.(2017)Klein, Falkner, Bartels, Hennig, and Hutter}]{klein2017fabolas}
Klein, A.; Falkner, S.; Bartels, S.; Hennig, P.; and Hutter, F. 2017.
\newblock Fast {Bayesian} Optimization of Machine Learning Hyperparameters on Large Datasets.
\newblock In \emph{Proceedings of the 20th International Conference on Artificial Intelligence and Statistics}, volume~54 of \emph{Proceedings of Machine Learning Research}, 528--536. PMLR.

\bibitem[{Le~Gratiet and Garnier(2014)}]{legratiet2014recursive}
Le~Gratiet, L.; and Garnier, J. 2014.
\newblock Recursive Co-Kriging Model for Design of Computer Experiments with Multiple Levels of Fidelity.
\newblock \emph{International Journal for Uncertainty Quantification}, 4(5): 365--386.

\bibitem[{Letham et~al.(2020)Letham, Calandra, Rai, and Bakshy}]{letham2020alebo}
Letham, B.; Calandra, R.; Rai, A.; and Bakshy, E. 2020.
\newblock Re-Examining Linear Embeddings for High-Dimensional {Bayesian} Optimization.
\newblock In \emph{Advances in Neural Information Processing Systems}, volume~33, 1546--1558.

\bibitem[{Li et~al.(2018)Li, Jamieson, DeSalvo, Rostamizadeh, and Talwalkar}]{li2018hyperband}
Li, L.; Jamieson, K.; DeSalvo, G.; Rostamizadeh, A.; and Talwalkar, A. 2018.
\newblock {Hyperband}: A Novel Bandit-Based Approach to Hyperparameter Optimization.
\newblock \emph{Journal of Machine Learning Research}, 18(185): 1--52.

\bibitem[{Mainini et~al.(2022)Mainini, Serani, Rumpfkeil, Minisci, Quagliarella, Pehlivan, Yildiz, Ficini, Pellegrini, Di~Fiore, Bryson, Nikbay, Diez, and Beran}]{mainini2022avt}
Mainini, L.; Serani, A.; Rumpfkeil, M.~P.; Minisci, E.; Quagliarella, D.; Pehlivan, H.; Yildiz, S.; Ficini, S.; Pellegrini, R.; Di~Fiore, F.; Bryson, D.; Nikbay, M.; Diez, M.; and Beran, P. 2022.
\newblock Analytical Benchmark Problems for Multifidelity Optimization Methods.
\newblock \emph{arXiv preprint arXiv:2204.07867}.

\bibitem[{March and Willcox(2012)}]{march2012provably}
March, A.; and Willcox, K. 2012.
\newblock Provably Convergent Multifidelity Optimization Algorithm Not Requiring High-Fidelity Derivatives.
\newblock \emph{AIAA Journal}, 50(5): 1079--1089.

\bibitem[{Mikkola et~al.(2023)Mikkola, Martinelli, Filstroff, and Kaski}]{mikkola2023rmfbo}
Mikkola, P.; Martinelli, J.; Filstroff, L.; and Kaski, S. 2023.
\newblock Multi-Fidelity {Bayesian} Optimization with Unreliable Information Sources.
\newblock In \emph{Proceedings of the 26th International Conference on Artificial Intelligence and Statistics}, volume 206 of \emph{Proceedings of Machine Learning Research}, 7425--7454. PMLR.

\bibitem[{M{\"u}ller, von Rohr, and Trimpe(2021)}]{muller2021gibo}
M{\"u}ller, S.; von Rohr, A.; and Trimpe, S. 2021.
\newblock Local Policy Search with {B}ayesian Optimization.
\newblock In \emph{Advances in Neural Information Processing Systems}, volume~34, 20708--20720.

\bibitem[{Papenmeier, Nardi, and Poloczek(2022)}]{papenmeier2022baxus}
Papenmeier, L.; Nardi, L.; and Poloczek, M. 2022.
\newblock Increasing the Scope as You Learn: Adaptive {Bayesian} Optimization in Nested Subspaces.
\newblock In \emph{Advances in Neural Information Processing Systems}, volume~35, 11586--11601.

\bibitem[{Perdikaris et~al.(2017)Perdikaris, Raissi, Damianou, Lawrence, and Karniadakis}]{perdikaris2017nonlinear}
Perdikaris, P.; Raissi, M.; Damianou, A.; Lawrence, N.~D.; and Karniadakis, G.~E. 2017.
\newblock Nonlinear Information Fusion Algorithms for Data-Efficient Multi-Fidelity Modelling.
\newblock \emph{Proceedings of the Royal Society A: Mathematical, Physical and Engineering Sciences}, 473(2198): 20160751.

\bibitem[{Poloczek, Wang, and Frazier(2017)}]{poloczek2017misokg}
Poloczek, M.; Wang, J.; and Frazier, P.~I. 2017.
\newblock Multi-Information Source Optimization.
\newblock In \emph{Advances in Neural Information Processing Systems}, volume~30.

\bibitem[{{\v{S}}ehi{\'c} et~al.(2022){\v{S}}ehi{\'c}, Gramfort, Salmon, and Nardi}]{sehic2022lassobench}
{\v{S}}ehi{\'c}, K.; Gramfort, A.; Salmon, J.; and Nardi, L. 2022.
\newblock LassoBench: A High-Dimensional Hyperparameter Optimization Benchmark Suite for Lasso.
\newblock In \emph{Proceedings of the First International Conference on Automated Machine Learning}, volume 188 of \emph{Proceedings of Machine Learning Research}, 2/1--24. PMLR.

\bibitem[{Shahriari et~al.(2016)Shahriari, Swersky, Wang, Adams, and de~Freitas}]{shahriari2016taking}
Shahriari, B.; Swersky, K.; Wang, Z.; Adams, R.~P.; and de~Freitas, N. 2016.
\newblock Taking the Human Out of the Loop: A Review of {Bayesian} Optimization.
\newblock \emph{Proceedings of the IEEE}, 104(1): 148--175.

\bibitem[{Spall(1992)}]{spall1992spsa}
Spall, J.~C. 1992.
\newblock Multivariate Stochastic Approximation Using a Simultaneous Perturbation Gradient Approximation.
\newblock \emph{IEEE Transactions on Automatic Control}, 37(3): 332--341.

\bibitem[{Takeno et~al.(2020)Takeno, Fukuoka, Tsukada, Koyama, Shiga, Takeuchi, and Karasuyama}]{takeno2020mfmes}
Takeno, S.; Fukuoka, H.; Tsukada, Y.; Koyama, T.; Shiga, M.; Takeuchi, I.; and Karasuyama, M. 2020.
\newblock Multi-Fidelity {Bayesian} Optimization with Max-Value Entropy Search and Its Parallelization.
\newblock In \emph{Proceedings of the 37th International Conference on Machine Learning}, volume 119 of \emph{Proceedings of Machine Learning Research}, 9334--9345. PMLR.

\bibitem[{Tang and Paulson(2024)}]{tang2024cages}
Tang, W.-T.; and Paulson, J.~A. 2024.
\newblock {CAGES}: Cost-Aware Gradient Entropy Search for Efficient Local Multi-Fidelity {Bayesian} Optimization.
\newblock arXiv:2405.07760.

\bibitem[{Toal(2015)}]{toal2015considerations}
Toal, D. J.~J. 2015.
\newblock Some Considerations Regarding the Use of Multi-Fidelity Kriging in the Construction of Surrogate Models.
\newblock \emph{Structural and Multidisciplinary Optimization}, 51(6): 1223--1245.

\bibitem[{Wang, Jin, and Doherty(2018)}]{wang2018mfb}
Wang, H.; Jin, Y.; and Doherty, J. 2018.
\newblock A Generic Test Suite for Evolutionary Multifidelity Optimization.
\newblock \emph{IEEE Transactions on Evolutionary Computation}, 22(6): 836--850.

\bibitem[{Wang et~al.(2016)Wang, Hutter, Zoghi, Matheson, and de~Freitas}]{wang2016rembo}
Wang, Z.; Hutter, F.; Zoghi, M.; Matheson, D.; and de~Freitas, N. 2016.
\newblock {Bayesian} Optimization in a Billion Dimensions via Random Embeddings.
\newblock \emph{Journal of Artificial Intelligence Research}, 55: 361--387.

\bibitem[{Wang and Jegelka(2017)}]{wang2017mes}
Wang, Z.; and Jegelka, S. 2017.
\newblock Max-Value Entropy Search for Efficient {Bayesian} Optimization.
\newblock In \emph{Proceedings of the 34th International Conference on Machine Learning}, volume~70 of \emph{Proceedings of Machine Learning Research}, 3627--3635. PMLR.

\bibitem[{Wu et~al.(2020)Wu, Toscano-Palmerin, Frazier, and Wilson}]{wu2019cfkg}
Wu, J.; Toscano-Palmerin, S.; Frazier, P.~I.; and Wilson, A.~G. 2020.
\newblock Practical Multi-Fidelity {Bayesian} Optimization for Hyperparameter Tuning.
\newblock In \emph{Proceedings of the 35th Conference on Uncertainty in Artificial Intelligence}, volume 115 of \emph{Proceedings of Machine Learning Research}, 788--798. PMLR.

\bibitem[{Xiong, Qian, and Wu(2013)}]{xiong2013sequential}
Xiong, S.; Qian, P. Z.~G.; and Wu, C. F.~J. 2013.
\newblock Sequential Design and Analysis of High-Accuracy and Low-Accuracy Computer Codes.
\newblock \emph{Technometrics}, 55(1): 37--46.

\bibitem[{Xu et~al.(2025)Xu, Wang, Phillips, and Zhe}]{xu2024standard}
Xu, Z.; Wang, H.; Phillips, J.~M.; and Zhe, S. 2025.
\newblock Standard {Gaussian} Process Is All You Need for High-Dimensional {Bayesian} Optimization.
\newblock In \emph{International Conference on Learning Representations}.

\bibitem[{Yi et~al.(2019)Yi, Gao, Li, Shoemaker, and Lu}]{yi2019online}
Yi, J.; Gao, L.; Li, X.; Shoemaker, C.~A.; and Lu, C. 2019.
\newblock An On-Line Variable-Fidelity Surrogate-Assisted Harmony Search Algorithm with Multi-Level Screening Strategy for Expensive Engineering Design Optimization.
\newblock \emph{Knowledge-Based Systems}, 170: 1--19.

\bibitem[{Yi, Shen, and Shoemaker(2020)}]{yi2020multifidelity}
Yi, J.; Shen, Y.; and Shoemaker, C.~A. 2020.
\newblock A Multi-Fidelity {RBF} Surrogate-Based Optimization Framework for Computationally Expensive Multi-Modal Problems with Application to Capacity Planning of Manufacturing Systems.
\newblock \emph{Structural and Multidisciplinary Optimization}, 62(4): 1787--1807.

\end{thebibliography}

\appendix
\setcounter{secnumdepth}{2}
\setcounter{section}{0}
\setcounter{equation}{0}
\setcounter{figure}{0}
\setcounter{table}{0}
\renewcommand{\thesection}{\Alph{section}}
\renewcommand{\thesubsection}{\thesection.\arabic{subsection}}
\renewcommand{\theequation}{S\arabic{equation}}
\renewcommand{\thefigure}{S\arabic{figure}}
\renewcommand{\thetable}{S\arabic{table}}
\setlength{\floatsep}{5pt plus 2pt minus 2pt}
\setlength{\dblfloatsep}{5pt plus 2pt minus 2pt}
\setlength{\textfloatsep}{7pt plus 2pt minus 2pt}
\setlength{\dbltextfloatsep}{7pt plus 2pt minus 2pt}
\setlength{\intextsep}{5pt plus 2pt minus 2pt}
\makeatletter
\setlength{\@fptop}{0pt}
\setlength{\@fpsep}{6pt plus 2pt}
\setlength{\@fpbot}{0pt plus 1fil}
\setlength{\@dblfptop}{0pt}
\setlength{\@dblfpsep}{6pt plus 2pt}
\setlength{\@dblfpbot}{0pt plus 1fil}
\makeatother

\section*{Technical Appendix}
\noindent
This appendix provides the theoretical analysis, benchmark definitions, extended experimental results, and implementation details supporting the main paper. Section A presents the theoretical analysis, Section B defines the benchmark suite and fidelity constructions, 
Section C provides additional empirical analyses supporting the main paper's conclusions,  Section D extends the empirical comparison to additional optimisation baselines, and Section E summarises the implementation details required for reproducibility.


\section{Theoretical Analysis}
\label{sec:properties}

The main paper hypothesises that, under sparse high-dimensional budgets, lower-fidelity evaluations are more valuable for recovering local optimisation structure than for refining global surrogate models. This section analyses the theoretical properties of the proposed direction mechanism.

\begin{assumptionS}[Local smoothness and observation noise]
\label{ass:smooth}
Fix a lower fidelity $m<M$ and an incumbent $\vc$ in the interior of
$\cX$. For every Rademacher direction used by the estimator, the points
$\vc\pm\mu\vdelta$ lie in $\cX$. The function $f^{(m)}$ is differentiable on a neighbourhood containing each line segment $\{\vc+t\vdelta:t\in[-\mu,\mu]\}$ and has an $L_m$-Lipschitz gradient there. The observation-noise variables are independent across evaluations and probe pairs, have zero mean, and have variance at most $\sigma_m^2$.
\end{assumptionS}

\subsection{Accuracy of the SPSA Estimator}

\begin{propS}[Coordinatewise bias and variance]
\label{prop:spsa}
Let $\hat{\vg}_{\mathrm{lo}}$ be the $k$-pair estimator in \maineq{12}, evaluated at fidelity $m$. Under Assumption~\ref{ass:smooth}, for each coordinate $\ell$,

\begin{equation}
\left|\E\!\left[\hat g_{\mathrm{lo},\ell}\right]-\partial_\ell f^{(m)}(\vc)\right|\leq \frac{L_m d\mu}{2}.
\label{eq:spsabias}
\end{equation}

Writing $\vg^{(m)}=\nabla f^{(m)}(\vc)$, its variance satisfies

\begin{equation}
\operatorname{Var}\!\left(\hat g_{\mathrm{lo},\ell}\right)\leq
\frac{3}{k}\left(\sum_{i\neq\ell}\bigl(g_i^{(m)}\bigr)^2+\frac{L_m^2\mu^2d^2}{4}+\frac{\sigma_m^2}{2\mu^2}\right).
\label{eq:spsavar}
\end{equation}

Thus, increasing the number of independent probe pairs reduces the
variance as $1/k$. Decreasing $\mu$ reduces the finite-difference bias
but increases the contribution from observation noise.
\end{propS}

\begin{proof}
Consider one probe pair and write \\
$\vg^{(m)}=\nabla f^{(m)}(\vc)$. By the fundamental theorem of calculus, \begin{align} &f^{(m)}(\vc+\mu\vdelta)-f^{(m)}(\vc-\mu\vdelta) \nonumber\\ &\qquad = \int_{-\mu}^{\mu} \nabla f^{(m)}(\vc+t\vdelta)^\top\vdelta\,dt \nonumber\\
&\qquad= 2\mu\,\vdelta^\top\vg^{(m)}+R(\vdelta),
\label{eq:symdiff}
\end{align}

where

\begin{equation}
R(\vdelta)=\int_{-\mu}^{\mu}\left[\nabla f^{(m)}(\vc+t\vdelta)-\vg^{(m)}
\right]^\top\vdelta\,dt.
\label{eq:remainder}
\end{equation}

The Lipschitz-gradient condition and

$\lVert\vdelta\rVert^2=d$ imply \begin{align}|R(\vdelta)|&\leq\int_{-\mu}^{\mu}L_m|t|\,\lVert\vdelta\rVert^2\,dt\nonumber\\&=L_m\mu^2d.
\label{eq:rembound}
\end{align}

Let $\varepsilon^+$ and $\varepsilon^-$ denote the independent noise terms in the two evaluations. Since each Rademacher component satisfies
$\Delta_\ell^{-1}=\Delta_\ell$, the $\ell$th coordinate of a probe-pair estimate is

\begin{align}
\hat g_{\mathrm{lo},\ell}^{(1)}={}&g_\ell^{(m)}+\sum_{i\neq\ell}g_i^{(m)}\Delta_i\Delta_\ell+\frac{R(\vdelta)\Delta_\ell}{2\mu}
\nonumber\\&+\frac{(\varepsilon^+-\varepsilon^-)\Delta_\ell}{2\mu}.
\label{eq:spsadecomp}
\end{align}

For $i\neq\ell$, independence and symmetry give
$\E[\Delta_i\Delta_\ell]=0$. The noise term also has zero mean.
Therefore,
\begin{align}\left|\E\!\left[\hat g_{\mathrm{lo},\ell}^{(1)}\right]
-g_\ell^{(m)}\right|&\leq\E\!\left[\frac{|R(\vdelta)|}{2\mu}\right]
\nonumber\\&\leq\frac{L_m d\mu}{2}.
\end{align}

This proves Eq.~\eqref{eq:spsabias}. Averaging over $k$ independent probe pairs does not change the bias.

For the variance decomposition, define
\begin{align*}
A&=\sum_{i\neq\ell}g_i^{(m)}\Delta_i\Delta_\ell,\\
B&=\frac{R(\vdelta)\Delta_\ell}{2\mu},\\
N&=\frac{(\varepsilon^+-\varepsilon^-)\Delta_\ell}{2\mu}.
\end{align*}
Since $\operatorname{Var}(X)\leq\E[X^2]$ and
$(a+b+c)^2\leq3(a^2+b^2+c^2)$,
\begin{equation}
\operatorname{Var}\!\left(\hat g_{\mathrm{lo},\ell}^{(1)}\right)
\leq3\left(\E[A^2]+\E[B^2]+\E[N^2]\right).
\label{eq:varsplit}
\end{equation}
The Rademacher identities, Eq.~\eqref{eq:rembound}, and independence respectively bound the gradient, remainder, and noise terms.
\end{proof}

Under uniformly bounded third directional derivatives, the symmetric
difference exhibits $O(\mu^2)$ bias rather than $O(\mu)$, as in classical SPSA analyses \citep{spall1992spsa,berahas2022theoretical}.

\subsection{Effect of Discrepancy Correction}

\begin{propS}[Error decomposition and improvement criterion]
\label{prop:correction}
Let $\delta_m=f^{(m)}-f$ be differentiable at $\vc$, and define

\begin{align*}
\boldsymbol{e}&=\hat{\vg}_{\mathrm{lo}}-\nabla f^{(m)}(\vc),\\
\boldsymbol{d}&=\nabla\delta_m(\vc),\\\widehat{\boldsymbol{d}}
&=\nabla\mu_{\delta_m}(\vc).
\end{align*}

For $S\in[0,1]$, define the corrected estimate
\[\hat{\vg}=\hat{\vg}_{\mathrm{lo}}-S\widehat{\boldsymbol{d}}.\]

Then

\begin{equation}
\hat{\vg}-\nabla f(\vc)=\boldsymbol{e}+(1-S)\boldsymbol{d}+S\left(
\boldsymbol{d}-\widehat{\boldsymbol{d}}\right),
\label{eq:corrdecomp}
\end{equation}

and hence

\begin{align}
\lVert\hat{\vg}-\nabla f(\vc)\rVert\leq{}&\lVert\boldsymbol{e}\rVert
+(1-S)\lVert\boldsymbol{d}\rVert\nonumber\\&+S\lVert\boldsymbol{d}-\widehat{\boldsymbol{d}}\rVert.
\label{eq:corrbound}
\end{align}

Let

\[\boldsymbol{u}=\hat{\vg}_{\mathrm{lo}}-\nabla f(\vc)=\boldsymbol{e}+\boldsymbol{d}\]

be the error of the uncorrected lower-fidelity estimate. The exact
reduction in squared error achieved by the correction is

\begin{equation}
\lVert\boldsymbol{u}\rVert^2-\lVert\hat{\vg}-\nabla f(\vc)\rVert^2
=2S\widehat{\boldsymbol{d}}^\top\boldsymbol{u}-
S^2\lVert\widehat{\boldsymbol{d}}\rVert^2.
\label{eq:corrgain}
\end{equation}

For $S>0$, the correction therefore improves the squared gradient error
if and only if

\begin{equation}
\widehat{\boldsymbol{d}}^\top\boldsymbol{u}>\frac{S}{2}
\lVert\widehat{\boldsymbol{d}}\rVert^2.
\label{eq:corrcriterion}
\end{equation}
\end{propS}

\begin{proof}
Differentiating $\delta_m=f^{(m)}-f$ gives
$\nabla f(\vc)=\nabla f^{(m)}(\vc)-\boldsymbol{d}$.
Substituting this identity into the corrected estimator and adding and
subtracting $S\boldsymbol{d}$ yields Eq.~\eqref{eq:corrdecomp};
Eq.~\eqref{eq:corrbound} follows from the triangle inequality.
Writing the corrected error as
$\boldsymbol{u}-S\widehat{\boldsymbol{d}}$, expanding its squared norm,
and rearranging gives Eq.~\eqref{eq:corrgain}. For $S>0$,
Eq.~\eqref{eq:corrcriterion} follows immediately.
\end{proof}

Proposition~\ref{prop:spsa} shows that the direction estimator uses a number of probe pairs independent of dimension and that averaging reduces its variance as $1/k$, while the probe radius controls the usual
bias--noise trade-off. Proposition~\ref{prop:correction} identifies the
precise alignment condition under which discrepancy correction improves the target-gradient estimate. Together, these results characterise the conditions under which the direction mechanism can recover useful local optimisation structure.


\section{Benchmark and Fidelity Definitions}
\label{sec:benchmarks}

The proposed allocation perspective concerns how lower-fidelity evaluations should be exploited rather than whether they exist. This section describes the benchmark suite and fidelity constructions used to evaluate that question across different dimensions, discrepancy structures, and optimisation landscapes.

\paragraph{Ambient and effective dimension.} The exact linear effective dimension equals the ambient dimension for Rosenbrock, Rastrigin-SR, and MFB7; Forrester is one-dimensional and Hartmann six-dimensional, and Borehole depends on at most seven linear combinations of its eight inputs. For Lasso-DNA, 43 of the 180 coordinates is an approximate axis-aligned estimate \citep{sehic2022lassobench}. The effective dimension of the XGBoost tasks is unmeasured. Scalability statements are restricted to the tested range of 1--180 dimensions.

\paragraph{Charged and measured costs.} Fidelity costs are charged, not measured. The measured ratios of lowest-fidelity to target-fidelity run time were $0.035$ for Lasso-DNA-180, $0.15$ for XGBoost-20, and $0.42$ for XGBoost-12, against a charged ratio of $0.1$.

All optimisers follow a maximisation convention. Synthetic functions are
therefore negated when their standard form is a minimisation problem. The common target-equivalent fidelity costs are $0.1$, $\sqrt{0.1}$, and $1$ for the lower, intermediate, and target levels, respectively. Borehole defines only one auxiliary model and is evaluated only in the two-level regime.

\paragraph{Forrester ($d=1$).}
Let

\begin{equation}
g(x)=(6x-2)^2\sin(12x-4),\qquad x\in[0,1].
\label{eq:forrester}
\end{equation}

The target and auxiliary levels are

\begin{align}
f_M(x)&=-g(x),\label{eq:forrester_target}\\
f_2(x)&=-\left[0.75g(x)+5(x-0.5)-2\right],\label{eq:forrester_mid}\\
f_1(x)&=-\left[0.5g(x)+10(x-0.5)-5\right].\label{eq:forrester_low}
\end{align}

The two-level regime uses $\{f_1,f_M\}$, and the three-level regime uses
$\{f_1,f_2,f_M\}$, following the standard Forrester family
\citep{forrester2008engineering}. The target reference value is
$f_M^\star=6.020740$.

\paragraph{Hartmann-6 ($d=6$).}
For $\vx\in[0,1]^6$ and resource fraction $z\in(0,1]$, define

\begin{equation}
f^{(z)}(\vx)=\sum_{i=1}^{4}\alpha_i(z)\exp\!\left[-\sum_{j=1}^{6}A_{ij}(x_j-P_{ij})^2\right],
\label{eq:hartmann}
\end{equation}

where

\begin{equation}
\alpha_i(z)=\alpha_i-0.1(1-z),\qquad\valpha=(1.0,1.2,3.0,3.2)^\top,
\label{eq:hartmann_alpha}
\end{equation}

and

\begin{equation}
\mA=\begin{bmatrix}
10&3&17&3.5&1.7&8\\
0.05&10&17&0.1&8&14\\
3&3.5&1.7&10&17&8\\
17&8&0.05&10&0.1&14
\end{bmatrix},
\end{equation}

\begin{equation}
\mP=10^{-4}
\begin{bmatrix}
1312&1696&5569&124&8283&5886\\
2329&4135&8307&3736&1004&9991\\
2348&1451&3522&2883&3047&6650\\
4047&8828&8732&5743&1091&381
\end{bmatrix}.
\end{equation}

The two-level regime uses $z\in\{0.2,1\}$, while the three-level regime
uses $z\in\{0.2,0.6,1\}$, following the construction of
\citet{kandasamy2016mfgpucb}. The target reference value is $3.32237$.

\paragraph{Borehole ($d=8$).\\}

For $\vx=(r_w,r,T_u,H_u,T_l,H_l,L,K_w)$, the target and lower-fidelity
models are

\begin{align}
f_M(\vx)&=-\frac{2\pi T_u(H_u-H_l)}{\ln(r/r_w)\left(1+\dfrac{2LT_u}{\ln(r/r_w)r_w^2K_w}+\dfrac{T_u}{T_l}\right)},\label{eq:borehole_target}\\
f_1(\vx)&=-\frac{5T_u(H_u-H_l)}{\ln(r/r_w)\left(1.5+\dfrac{2LT_u}{\ln(r/r_w)r_w^2K_w}+\dfrac{T_u}{T_l}\right)}.
\label{eq:borehole_low}
\end{align}

The input ranges are
\begin{align*}
r_w&\in[0.05,0.15], & r&\in[100,50000],\\
T_u&\in[63070,115600], & H_u&\in[990,1110],\\
T_l&\in[63.1,116], & H_l&\in[700,820],\\
L&\in[1120,1680], & K_w&\in[9855,12045].
\end{align*}

This is the two-model construction of \citet{xiong2013sequential}; no
intermediate level is introduced. The target reference value is
$-7.819688$.

\paragraph{Rosenbrock ($d\in\{20,100\}$).}

For $\vx\in[-2,2]^d$, define

\begin{equation}
g(\vx)=\sum_{i=1}^{d-1}\left[100(x_{i+1}-x_i^2)^2+(1-x_i)^2\right].
\end{equation}

For fidelity parameter $\varphi\in\{2500,5000,10000\}$, let

\begin{align}
\Theta(\varphi)&=1-10^{-4}\varphi,\\e_r(\vx,\varphi)&=\sum_{i=1}^{d}\Theta(\varphi)\cos\!\left(10\pi\Theta(\varphi)x_i+\frac{\pi}{2}\Theta(\varphi)+\pi\right),\\f^{(\varphi)}(\vx)&=\left[g(\vx)+e_r(\vx,\varphi)\right].
\label{eq:rosenbrock_mf}
\end{align}

The lower, intermediate, and target levels correspond to
$\varphi=2500$, $5000$, and $10000$, respectively. At the target level,
$\Theta(10000)=0$ and the discrepancy vanishes. The reference value is
$0$. The construction uses the resolution-error family of
\citet{wang2018mfb}.

\paragraph{Rastrigin-SR ($d\in\{20,50,100\}$).}

Let $\vx^\star=0.1\boldsymbol{1}$ and $\vx\in[-0.1,0.2]^d$. The rotation matrix is

\begin{equation}
\mR=G_{d-1}\cdots G_2G_1,
\end{equation}

where $G_i$ is the identity except for a two-dimensional Givens rotation
by $0.2$ radians in coordinates $(i,i+1)$. With $\vz=\mR(\vx-\vx^\star)$, the target base function is

\begin{equation}
g(\vz)=\sum_{i=1}^{d}\left[z_i^2+1-\cos(10\pi z_i)\right].
\end{equation}

For $\varphi\in\{2500,5000,10000\}$,

\begin{align}
\Theta(\varphi)&=1-10^{-4}\varphi,\\e_r(\vz,\varphi)&=\sum_{i=1}^{d}\Theta(\varphi)\cos^2\!\left(10\pi\Theta(\varphi)z_i+\frac{\pi}{2}\Theta(\varphi)+\pi\right),\\f^{(\varphi)}(\vx)&=\left[g(\vz)+e_r(\vz,\varphi)\right].
\label{eq:rastrigin_mf}
\end{align}

The fidelity ordering is the same as for Rosenbrock. The reference value
is $0$. This is the dimension-generic shifted-rotated construction of the AVT-331 benchmark set \citep{mainini2022avt}.

\paragraph{MFB7-50 ($d=50$).}

For $\vx\in[-1,1]^{50}$, define

\begin{align}
g(\vx)&=d+\sum_{i=1}^{d}\left[x_i^2-\cos(10\pi x_i)\right],\\
\Theta(\varphi)&=1-10^{-4}\varphi,\\
a_i(\vx,\varphi)&=\Theta(\varphi)(1-|x_i|),\\
e(\vx,\varphi)&=\sum_{i=1}^{d}a_i(\vx,\varphi)
\cos\!\left(10\pi\Theta(\varphi)x_i+
\frac{\pi}{2}\Theta(\varphi)+\pi\right),\\
f^{(\varphi)}(\vx)&=-\left[g(\vx)+e(\vx,\varphi)\right].
\label{eq:mfb7}
\end{align}

Again, $\varphi\in\{2500,5000,10000\}$ identifies the lower,
intermediate, and target levels. The spatially varying factor
$1-|x_i|$ makes the auxiliary models least accurate near the target
optimum. The reference value is $0$ \citep{wang2018mfb}.

\paragraph{Lasso-DNA ($d=180$).}

The objective is the negative weighted-Lasso cross-validation loss for
the DNA task from LassoBench \citep{sehic2022lassobench}, with
$\vx\in[-1,1]^{180}$. LassoBench provides the discrete coordinate-descent tolerances $\{0.2,0.1,10^{-2},10^{-3},10^{-4}\}$. The two-level regime uses tolerances $0.2$ and $10^{-4}$; the three-level regime adds the middle published level $10^{-2}$. The frozen target reference value is

\begin{equation}
f_M^\star=-0.01917
\end{equation}

obtained from an independent 500-point target-fidelity random search
followed by three coordinate-refinement sweeps.

\paragraph{XGBoost-20 ($d=20$).}
The objective is the mean validation accuracy on the scikit-learn digits
dataset. Three-fold stratified cross-validation uses shuffled folds with
random state $12345$. Within each fold, the training indices are placed in a fixed random order using seeds $8801$, $8802$, and $8803$, so smaller resource levels form nested training subsets. A resource fraction $r$ controls both the training-set fraction and the number of boosting trees:

\begin{align}
n_{\mathrm{train}}
&=\max\{100,\operatorname{round}(rN_{\mathrm{train}})\},\\
n_{\mathrm{trees}}&=\max\{10,\operatorname{round}(400r)\}.
\end{align}

Consequently, computational work scales approximately as $r^2$, and the
charged cost is $r^2$. The two-level regime uses $r\in\{\sqrt{0.1},1\}$; the three-level regime uses
$r\in\{\sqrt{0.1},0.1^{1/4},1\}$. Table~\ref{tab:xgb20space} gives the
exact search space. The target reference value is the accuracy upper bound $1$, so the reported absolute error is $1$ minus the best target-fidelity accuracy.

\begin{table*}[t]
\centering
\renewcommand{\arraystretch}{1.12}
\setlength{\tabcolsep}{5pt}
\begin{tabular}{@{}clcl@{}}
\toprule
\textbf{Index} & \textbf{XGBoost parameter} & \textbf{Search interval}
& \textbf{Transformation} \\
\midrule
0  & \texttt{learning\_rate}     & $[-3,0]$   & $10^{x_0}$ \\
1  & \texttt{max\_depth}         & $[1,14]$   & nearest integer \\
2  & \texttt{min\_child\_weight} & $[0,20]$   & identity \\
3  & \texttt{subsample}          & $[0.3,1]$  & identity \\
4  & \texttt{colsample\_bytree}  & $[0.3,1]$  & identity \\
5  & \texttt{colsample\_bylevel} & $[0.3,1]$  & identity \\
6  & \texttt{colsample\_bynode}  & $[0.3,1]$  & identity \\
7  & \texttt{reg\_alpha}         & $[-5,2]$   & $10^{x_7}$ \\
8  & \texttt{reg\_lambda}        & $[-5,2]$   & $10^{x_8}$ \\
9  & \texttt{gamma}              & $[0,10]$   & identity \\
10 & \texttt{max\_delta\_step}   & $[0,10]$   & identity \\
11 & \texttt{max\_leaves}        & $[0,64]$   & nearest integer \\
12 & \texttt{max\_bin}           & $[5,10]$   & nearest integer to $2^{x_{12}}$ \\
13 & \texttt{booster}            & $[0,1]$    & \texttt{dart} if $x_{13}\geq0.5$, otherwise \texttt{gbtree} \\
14 & \texttt{grow\_policy}       & $[0,1]$    & \texttt{lossguide} if $x_{14}\geq0.5$, otherwise \texttt{depthwise} \\
15 & \texttt{rate\_drop}         & $[0,0.6]$  & active for \texttt{dart} \\
16 & \texttt{skip\_drop}         & $[0,0.6]$  & active for \texttt{dart} \\
17 & \texttt{one\_drop}          & $[0,1]$    & true if $x_{17}\geq0.5$ \\
18 & \texttt{normalize\_type}    & $[0,1]$    & \texttt{forest} if $x_{18}\geq0.5$, otherwise \texttt{tree} \\
19 & \texttt{base\_score}        & $[-1,1]$   & $(1+e^{-x_{19}})^{-1}$ \\
\bottomrule
\end{tabular}
\caption{Search space for XGBoost-20. The classifier uses
\texttt{tree\_method=hist}, CPU execution, one internal thread, and random
state $17$.}
\label{tab:xgb20space}
\end{table*}

\paragraph{XGBoost-12 ($d=12$).}
The objective is the mean validation accuracy of an XGBoost classifier
on the scikit-learn breast-cancer dataset. Three-fold stratified
cross-validation uses shuffled folds with random state $0$. A resource
fraction $r$ controls the number of boosting trees,

\begin{equation}
n_{\mathrm{trees}}=\max\{5,\operatorname{round}(100r)\}.
\end{equation}

The two-level regime uses $r\in\{0.1,1\}$ and therefore 10 and 100 trees. The three-level regime uses $r\in\{0.1,\sqrt{0.1},1\}$ and therefore 10, 32, and 100 trees. The charged cost equals $r$. The reference value used for absolute error is $0.9754$, obtained from an offline 500-point random search followed by coordinate refinement at the target fidelity.

\begin{table}[t]
\centering
\small
\renewcommand{\arraystretch}{1.12}
\setlength{\tabcolsep}{5pt}
\resizebox{\columnwidth}{!}{%
\begin{tabular}{@{}clcl@{}}
\toprule
\textbf{Index} & \textbf{XGBoost parameter} & \textbf{Search interval}
& \textbf{Map to class. para} \\
\midrule
0  & \texttt{learning\_rate}     & $[-3,0]$  & $10^{x_0}$ \\
1  & \texttt{max\_depth}         & $[1,12]$  & $\operatorname{round}(x_1)$ \\
2  & \texttt{min\_child\_weight} & $[0,10]$  & Identity \\
3  & \texttt{subsample}          & $[0.3,1]$ & Identity \\
4  & \texttt{colsample\_bytree}  & $[0.3,1]$ & Identity \\
5  & \texttt{colsample\_bylevel} & $[0.3,1]$ & Identity \\
6  & \texttt{colsample\_bynode}  & $[0.3,1]$ & Identity \\
7  & \texttt{reg\_alpha}         & $[-4,1]$  & $10^{x_7}$ \\
8  & \texttt{reg\_lambda}        & $[-4,1]$  & $10^{x_8}$ \\
9  & \texttt{gamma}              & $[0,5]$   & Identity \\
10 & \texttt{max\_delta\_step}   & $[0,5]$   & Identity \\
11 & \texttt{scale\_pos\_weight} & $[-1,1]$  & $10^{x_{11}}$ \\
\bottomrule
\end{tabular}%
}
\caption{Search space for XGBoost-12. The classifier uses
\texttt{tree\_method=hist}, CPU execution, one internal thread, and
random state 0.}
\label{tab:xgb12-space}
\end{table}

\paragraph{Observation noise and reference values.}
Forrester, Hartmann-6, Borehole, Rosenbrock, Rastrigin-SR, and MFB7 use
independent zero-mean Gaussian observation noise with standard deviation
$0.01$. XGBoost-12, XGBoost-20, and Lasso-DNA are deterministic under the fixed folds, subsets, solver, and random seeds described above. Reported error is the absolute difference between the best observed target-fidelity value and the benchmark-specific target reference value stated in this section.

The benchmark suite is designed to evaluate whether lower fidelities remain locally informative despite inaccurate global values and sparse high-dimensional observations. The reported domains, fidelity maps, noise models, and reference values enable reproduction of the empirical results in the main paper.

\section{Additional Experimental Results}
\label{sec:main}

This section provides additional analyses that examine the robustness of the main paper's conclusions under alternative summaries and experimental settings.

\begin{figure}[t]
\centering
\includegraphics[width=\linewidth]
{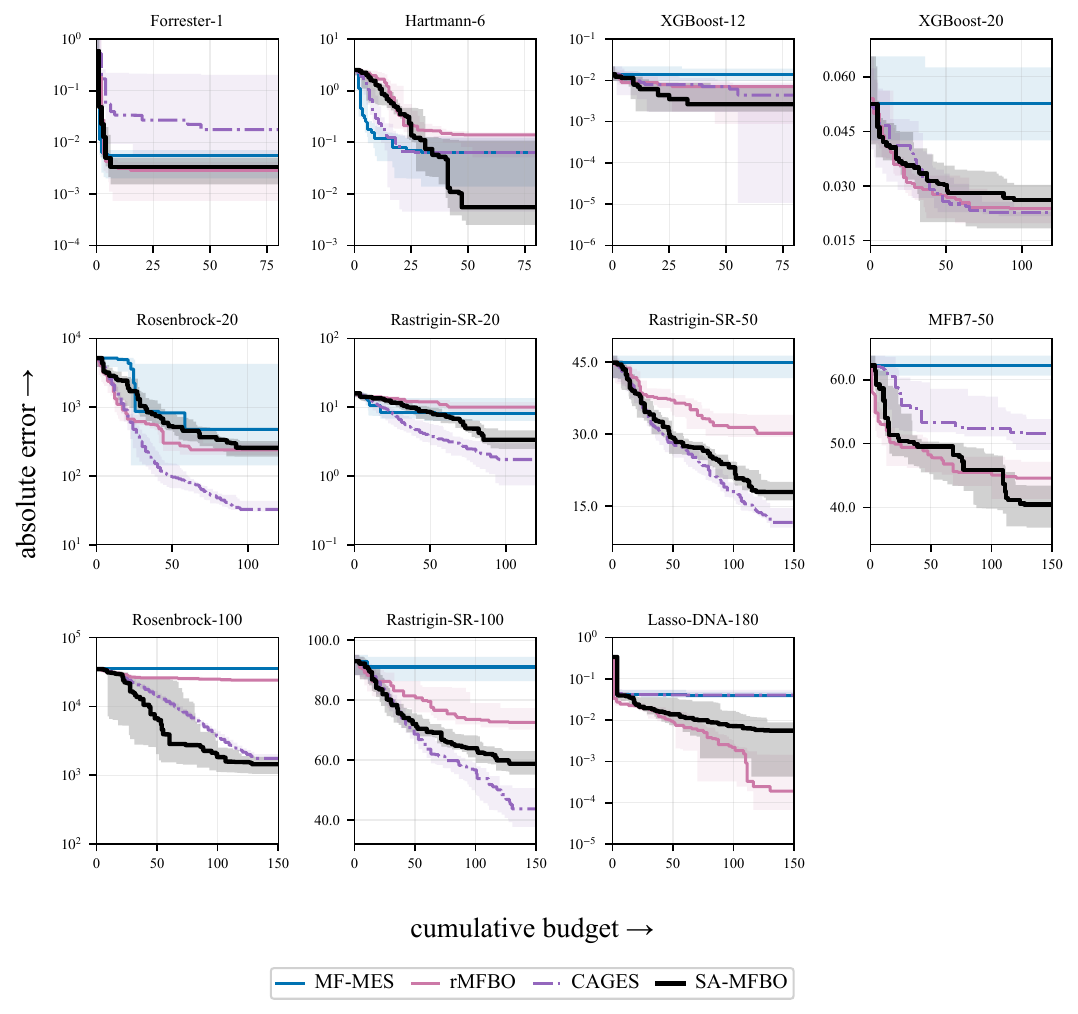}
\caption{Three-level convergence of median best-observed target-fidelity
absolute error for SA-MFBO and the three multi-fidelity baselines. Shaded regions show 95\% bootstrap intervals.}
\label{fig:main3}
\end{figure}

Figure~\ref{fig:main3} extends the convergence analysis to the three-level regime. Table~\ref{tab:focused_significance} reports the corresponding Holm-adjusted significance tests for the four main baselines.

\begin{table*}[t]
\centering
\small
\setlength{\tabcolsep}{3.2pt}
\renewcommand{\arraystretch}{1.12}

\begin{tabular}{lcccccccc}
\toprule
& \multicolumn{4}{c}{Two-level regime}
& \multicolumn{4}{c}{Three-level regime} \\
\cmidrule(lr){2-5}
\cmidrule(lr){6-9}

Benchmark
& SF-MES& MF-MES& rMFBO& CAGES& SF-MES& MF-MES& rMFBO& CAGES \\
\midrule
Forrester
& $0.0684\,\uparrow$
& $1.0000\,\uparrow$
& $0.5860\,\uparrow$
& $0.0684\,\downarrow$
& $1.0000\,\uparrow$
& $0.3870\,\downarrow$
& $1.0000\,\uparrow$
& $\mathbf{0.0273}\,\downarrow$
\\

Hartmann
& $1.0000\,\downarrow$
& $1.0000\,\downarrow$
& $0.6540\,\downarrow$
& $0.4200\,\downarrow$
& $0.6970\,\downarrow$
& $0.3870\,\downarrow$
& $\mathbf{0.0215}\,\downarrow$
& $0.0977\,\downarrow$
\\

Borehole
& $\mathbf{0.0234}\,\downarrow$
& $\mathbf{0.0234}\,\downarrow$
& $\mathbf{0.0234}\,\downarrow$
& $\mathbf{0.0234}\,\downarrow$
& \multicolumn{4}{c}{--}
\\

XGBoost-12
& $0.5270\,\downarrow$
& $\mathbf{0.0234}\,\downarrow$
& $0.6540\,\downarrow$
& $0.7730\,\downarrow$
& $0.2580\,\downarrow$
& $\mathbf{0.0215}\,\downarrow$
& $1.0000\,\downarrow$
& $1.0000\,\downarrow$
\\

XGBoost-20
& $1.0000\,\downarrow$
& $\mathbf{0.0234}\,\downarrow$
& $0.6540\,\uparrow$
& $0.8630\,\downarrow$
& $1.0000\,\uparrow$
& $\mathbf{0.0215}\,\downarrow$
& $1.0000\,\uparrow$
& $1.0000\,\uparrow$
\\

Rosenbrock-20
& $\mathbf{0.0234}\,\uparrow$
& $\mathbf{0.0234}\,\downarrow$
& $0.1910\,\uparrow$
& $\mathbf{0.0234}\,\uparrow$
& $0.1860\,\uparrow$
& $0.2520\,\downarrow$
& $1.0000\,\uparrow$
& $\mathbf{0.0215}\,\uparrow$
\\

Rastrigin-SR-20
& $0.1170\,\downarrow$
& $\mathbf{0.0234}\,\downarrow$
& $0.0781\,\downarrow$
& $0.7730\,\uparrow$
& $0.1170\,\downarrow$
& $\mathbf{0.0215}\,\downarrow$
& $\mathbf{0.0273}\,\downarrow$
& $0.2580\,\uparrow$
\\

Rastrigin-SR-50
& $\mathbf{0.0234}\,\downarrow$
& $\mathbf{0.0234}\,\downarrow$
& $\mathbf{0.0234}\,\downarrow$
& $0.0684\,\uparrow$
& $\mathbf{0.0215}\,\downarrow$
& $\mathbf{0.0215}\,\downarrow$
& $\mathbf{0.0215}\,\downarrow$
& $\mathbf{0.0215}\,\uparrow$
\\

MFB7-50
& $1.0000\,\downarrow$
& $\mathbf{0.0234}\,\downarrow$
& $0.6540\,\downarrow$
& $\mathbf{0.0469}\,\downarrow$
& $0.0781\,\downarrow$
& $\mathbf{0.0215}\,\downarrow$
& $0.2440\,\downarrow$
& $\mathbf{0.0215}\,\downarrow$
\\

Rosenbrock-100
& $\mathbf{0.0234}\,\downarrow$
& $\mathbf{0.0234}\,\downarrow$
& $\mathbf{0.0234}\,\downarrow$
& $0.8630\,\downarrow$
& $\mathbf{0.0215}\,\downarrow$
& $\mathbf{0.0215}\,\downarrow$
& $\mathbf{0.0215}\,\downarrow$
& $1.0000\,\downarrow$
\\

Rastrigin-SR-100
& $\mathbf{0.0234}\,\downarrow$
& $\mathbf{0.0234}\,\downarrow$
& $\mathbf{0.0234}\,\downarrow$
& $\mathbf{0.0234}\,\uparrow$
& $\mathbf{0.0352}\,\downarrow$
& $\mathbf{0.0215}\,\downarrow$
& $\mathbf{0.0215}\,\downarrow$
& $\mathbf{0.0273}\,\uparrow$
\\

Lasso-DNA-180
& $1.0000\,\downarrow$
& $\mathbf{0.0234}\,\downarrow$
& $0.8460\,\downarrow$
& $\mathbf{0.0234}\,\downarrow$
& $0.0957\,\uparrow$
& $\mathbf{0.0215}\,\downarrow$
& $0.0586\,\uparrow$
& $\mathbf{0.0215}\,\downarrow$
\\

\midrule

Significant SA-MFBO wins
& 4 & 10 & 4 & 3
& 3 & 8 & 5 & 3
\\

Significant baseline wins
& 1 & 0 & 0 & 2
& 0 & 0 & 0 & 3
\\

\midrule

\multicolumn{9}{l}{
\textbf{Overall: 40 significant differences favour SA-MFBO and
6 favour a baseline.}
}
\\

\bottomrule
\end{tabular}

\caption{Holm-adjusted $p$-values from paired two-sided Wilcoxon tests
comparing SA-MFBO with the four main baselines over ten matched seeds.
A downward arrow indicates that SA-MFBO has the lower median final
error, whereas an upward arrow indicates that the corresponding
baseline has the lower median. Bold entries are significant at the
$0.05$ level after Holm correction. The Holm adjustment is applied
separately across benchmarks for each baseline and fidelity regime.
Borehole has no three-level regime.}
\label{tab:focused_significance}
\end{table*}

\section{Extended Baseline Comparisons}
\label{sec:allresults}

The main paper compares SA-MFBO with four baselines that use lower-fidelity information globally or locally. This section broadens the comparison to additional optimisation methods to assess whether the observed gains could instead be explained by alternative search strategies.

The extended comparison includes eight baselines: Random search,
CMA-ES, SF-LogEI, TuRBO, SF-MES, MF-MES, rMFBO, and CAGES. Together
with SA-MFBO, this gives nine methods. Random search and CMA-ES provide
surrogate-free controls. SF-LogEI and TuRBO evaluate target-fidelity
value search, while SF-MES controls for the acquisition family.
MF-MES and rMFBO represent global surrogate refinement, and CAGES uses
lower-fidelity evaluations to estimate information about the target
gradient
\citep{
bergstra2012random,
hansen2001cmaes,
jones1998efficient,
eriksson2019turbo,
wang2017mes,
takeno2020mfmes,
mikkola2023rmfbo,
tang2024cages}. Tables~\ref{tab:supp2level} and~\ref{tab:supp3level}
summarise final optimisation performance across all methods.

\begin{table*}[t]
\centering
\small
\setlength{\tabcolsep}{1mm}

\resizebox{\linewidth}{!}{%
\begin{tabular}{lrccccccccc}
\toprule
Benchmark & $d$ & Rand. & CMA-ES & SF-LogEI & TuRBO &
SF-MES & MF-MES & rMFBO & CAGES & SA-MFBO \\
\midrule

\multicolumn{11}{@{}l}{
\emph{Panel A: direction mechanism gated ($d<15$)}
}\\

Forrester
& 1 & 0.0064 & 0.0028 & \textbf{0.0025} & 0.0028
& 0.0033 & 0.0056 & 0.0030 & 0.0909 & 0.0065 \\

Hartmann
& 6 & 1.19 & 0.558 & 0.184 & 0.059
& 0.135 & 0.108 & 0.140 & 0.0656 & \textbf{0.0526} \\

Borehole
& 8 & 7.30 & 2.86 & 7.00 & 4.80
& 7.17 & 10.1 & 6.33 & 4.68 & \textbf{0.00636} \\

XGBoost-12
& 12 & 0.0061 & 0.0053 & 0.0053 & \textbf{0.0035}
& 0.0061 & 0.0158 & 0.0053 & 0.0070 & 0.0053 \\

\midrule

\multicolumn{11}{@{}l}{
\emph{Panel B: direction mechanism active ($d\geq15$)}
}\\

XGBoost-20
& 20 & 0.040 & 0.026 & 0.022 & 0.023
& 0.024 & 0.049 & \textbf{0.020} & 0.026 & 0.023 \\

Rosenbrock
& 20 & 2930 & 2260 & 161 & 189
& 196 & 4140 & 241 & \textbf{36.2} & 356 \\

Rastrigin-SR
& 20 & 12.3 & 12.0 & 7.19 & 2.69
& 5.77 & 8.48 & 6.90 & \textbf{1.63} & 1.67 \\

Rastrigin-SR
& 50 & 38.2 & 36.5 & 29.7 & 23.4
& 30.9 & 42.9 & 32.7 & \textbf{13.2} & 16.8 \\

MFB7-50
& 50 & 53.0 & 52.7 & 44.6 & 49.4
& 45.1 & 59.5 & 44.0 & 51.4 & \textbf{43.4} \\

Rosenbrock
& 100 & 29500 & 28700 & 23300 & 17000
& 25700 & 36200 & 25200 & 2000 & \textbf{1880} \\

Rastrigin-SR
& 100 & 82.0 & 83.8 & 75.9 & 74.9
& 76.3 & 92.5 & 76.0 & \textbf{49.8} & 55.9 \\

Lasso-DNA
& 180 & 0.0215 & 0.0108 & $3.0\times10^{-4}$ & 0.0047
& $5.9\times10^{-4}$ & 0.0403 & $3.9\times10^{-4}$ & 0.0391 & $\mathbf{2.4\times10^{-4}}$ \\

\midrule

Mean rank
& & 7.75 & 5.92 & 3.42 & 3.25
& 4.58 & 8.00 & 4.83 & 4.17 & \textbf{3.08} \\

\bottomrule
\end{tabular}
}
\caption{Two-level final absolute error, reported as the median over
ten matched seeds. Bold entries indicate the lowest median for each
benchmark, and the final row reports the mean rank. The direction
mechanism is gated for $d<15$ and active for $d\geq15$.}
\label{tab:supp2level}
\end{table*}

\begin{table*}[h]
\centering
\small
\setlength{\tabcolsep}{1mm}
\resizebox{\linewidth}{!}{%
\begin{tabular}{lrccccccccc}
\toprule
Benchmark & $d$ & Rand. & CMA-ES & SF-LogEI & TuRBO &SF-MES & MF-MES & rMFBO & CAGES & SA-MFBO \\
\midrule

\multicolumn{11}{@{}l}{
\emph{Panel A: direction mechanism gated ($d<15$)}
}\\

Forrester
& 1 & 0.0064 & 0.0028 & \textbf{0.0025} & 0.0028
& 0.0033 & 0.0055 & 0.0028 & 0.0439 & 0.0034 \\

Hartmann
& 6 & 1.19 & 0.558 & 0.109 & 0.059
& 0.128 & 0.064 & 0.139 & 0.0639 & \textbf{0.0055} \\

XGBoost-12
& 12 & 0.0061 & 0.0053 & 0.0044 & 0.0035
& 0.0061 & 0.0140 & 0.0070 & 0.0044 & \textbf{0.0026} \\

\midrule

\multicolumn{11}{@{}l}{
\emph{Panel B: direction mechanism active ($d\geq15$)}
}\\

XGBoost-20
& 20 & 0.040 & 0.026 & \textbf{0.022} & 0.023
& 0.024 & 0.053 & 0.024 & 0.023 & 0.026 \\

Rosenbrock
& 20 & 2930 & 2260 & 161 & 189
& 196 & 476 & 239 & \textbf{32.6} & 256 \\

Rastrigin-SR
& 20 & 12.3 & 12.0 & 7.19 & 2.69
& 5.77 & 8.21 & 10.0 & \textbf{1.73} & 3.35 \\

Rastrigin-SR
& 50 & 38.2 & 36.5 & 29.7 & 23.4
& 30.9 & 44.9 & 30.2 & \textbf{11.6} & 18.0 \\

MFB7-50
& 50 & 53.0 & 52.7 & 44.6 & 49.4
& 45.1 & 62.3 & 44.6 & 51.6 & \textbf{40.5} \\

Rosenbrock
& 100 & 29500 & 28700 & 23300 & 17000
& 25700 & 35100 & 24100 & 1780 & \textbf{1700} \\

Rastrigin-SR
& 100 & 82.0 & 83.8 & 75.9 & 74.9
& 76.3 & 91.0 & 72.6 & \textbf{43.7} & 58.8 \\

Lasso-DNA
& 180 & 0.0215 & 0.0108 & $3.0\times10^{-4}$ & 0.0047
& $5.9\times10^{-4}$ & 0.0407 & \textbf{$2.2\times10^{-4}$} & 0.0402 & 0.0056 \\

\midrule

Mean rank
& & 8.09 & 6.64 & 3.36 & 3.55
& 4.73 & 7.73 & 4.27 & 3.73 & \textbf{2.91} \\

\bottomrule
\end{tabular}
}

\caption{Three-level final absolute error, reported as the median over
ten matched seeds. The layout follows
Table~\ref{tab:supp2level}. Borehole is omitted because it has no
intermediate fidelity.}
\label{tab:supp3level}
\end{table*}

\subsection{Median Convergence for All Methods}

\begin{figure}[t]
\centering
\includegraphics[width=\linewidth]
{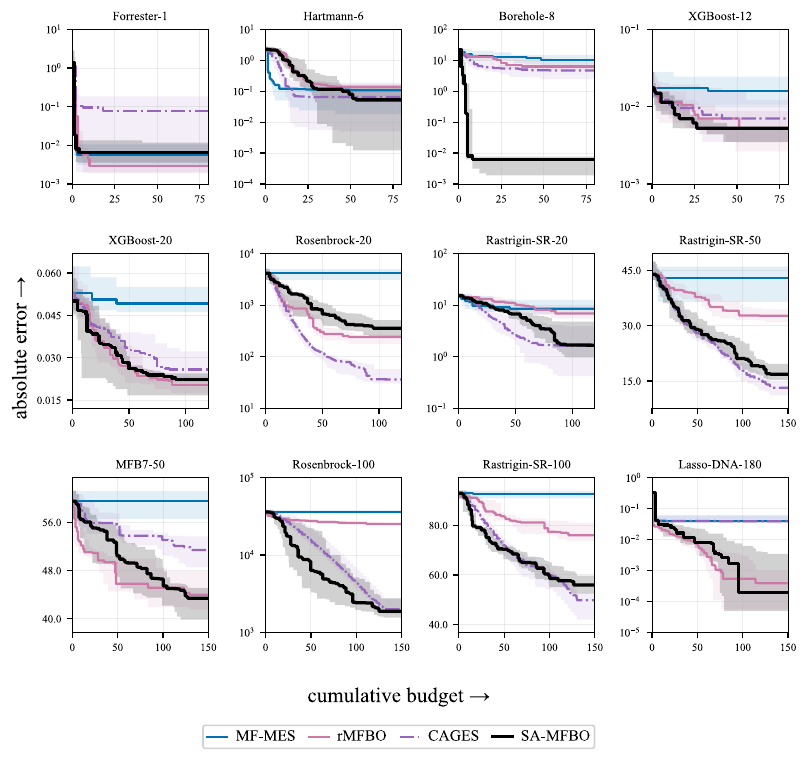}
\caption{Two-level convergence of median best-observed target-fidelity absolute error for SA-MFBO and the eight baselines. Shaded regions show 95\% bootstrap intervals.}
\label{fig:allmedian2}
\end{figure}

\begin{figure}[t]
\centering
\includegraphics[width=\linewidth]
{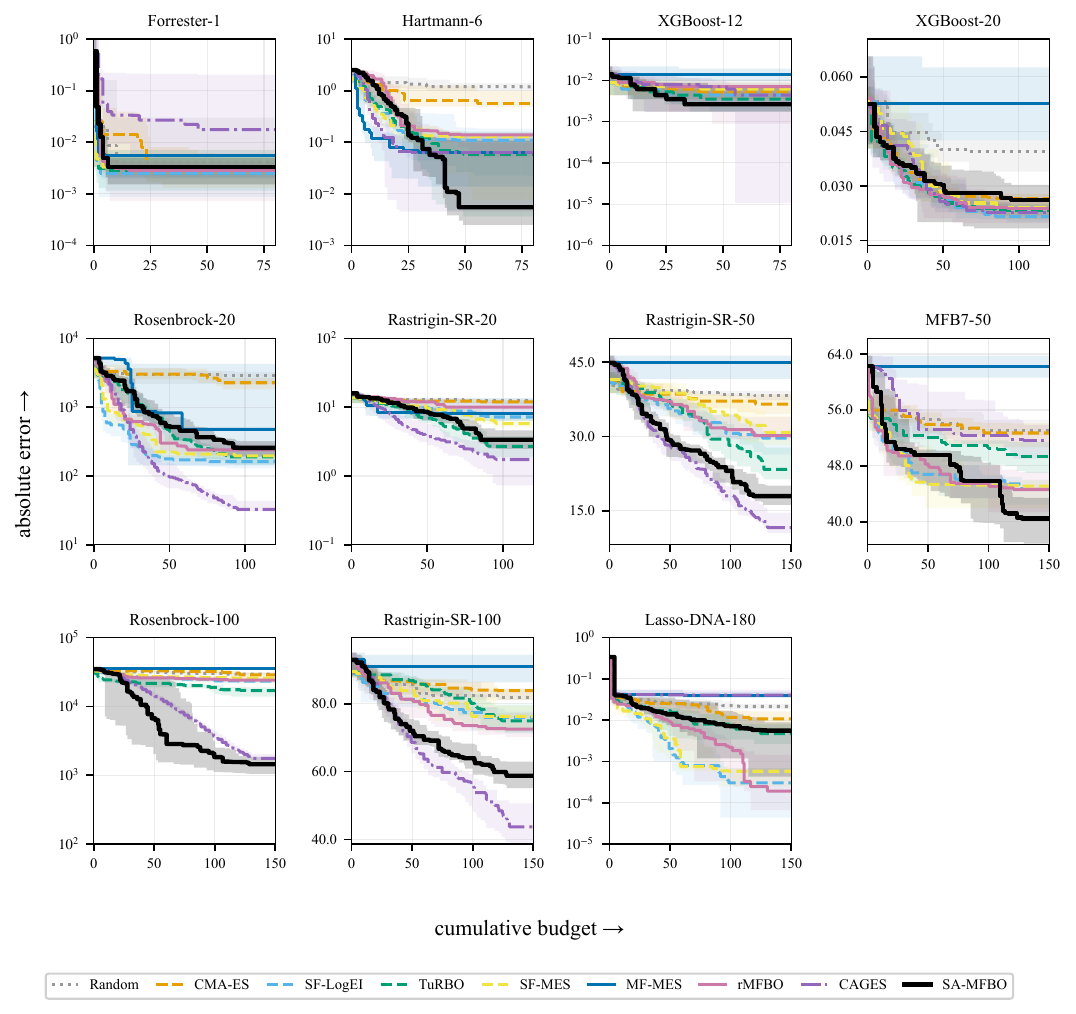}
\caption{Three-level convergence of median best-observed target-fidelity absolute error for SA-MFBO and the eight baselines. Shaded regions show 95\% bootstrap intervals. Borehole is omitted.}
\label{fig:allmedian3}
\end{figure}

Figures~\ref{fig:allmedian2} and~\ref{fig:allmedian3} examine whether the performance advantage emerges consistently throughout optimisation or only near the evaluation budget limit. Comparisons with Random search and CMA-ES assess performance against surrogate-free optimisation.

\subsection{Mean Convergence as a Sensitivity Analysis}

\begin{figure}[t]
\centering
\includegraphics[width=\linewidth]
{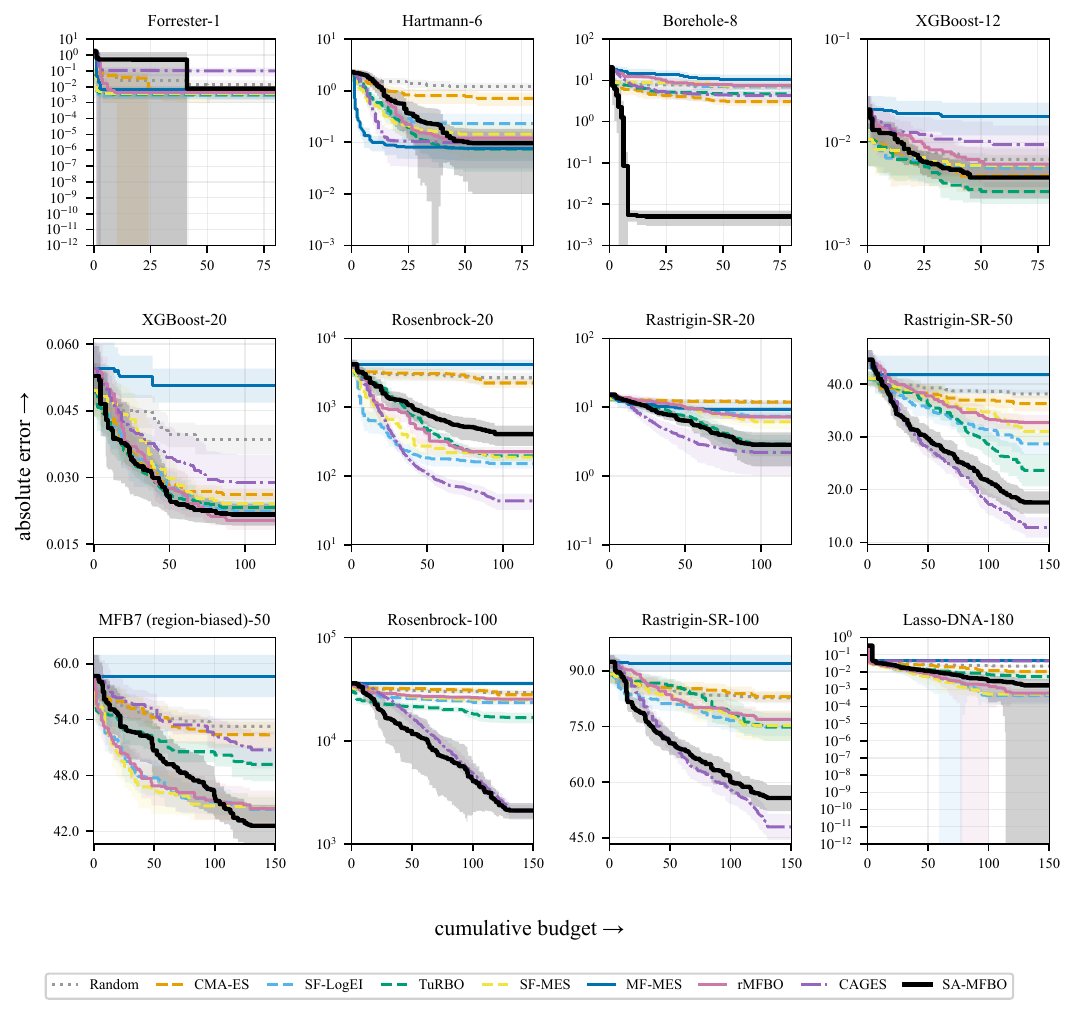}
\caption{Two-level convergence of mean best-observed target-fidelity
absolute error for SA-MFBO and the eight baselines. Shaded regions show
95\% bootstrap intervals.}
\label{fig:mean2}
\end{figure}

\begin{figure}[t]
\centering
\includegraphics[width=\linewidth]
{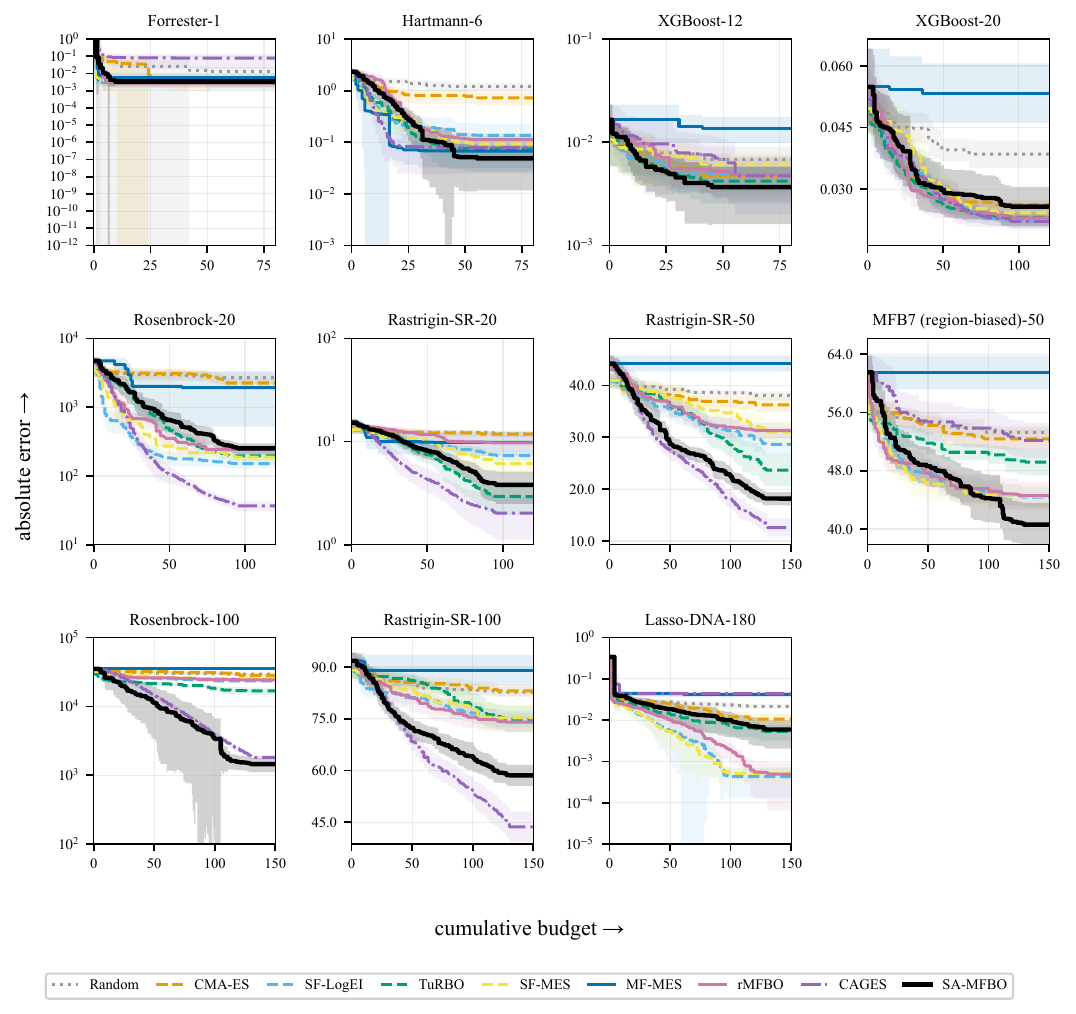}
\caption{Three-level convergence of mean best-observed target-fidelity
absolute error for SA-MFBO and the eight baselines. Shaded regions show
95\% bootstrap intervals. Borehole is omitted.}
\label{fig:mean3}
\end{figure}

The main paper emphasises median performance because optimisation errors may be skewed across seeds. Figures~\ref{fig:mean2} and~\ref{fig:mean3} examine whether the same conclusions hold for mean performance.

\subsection{Per-Seed Final-Error Distributions}

\begin{figure}[t]
\centering
\includegraphics[width=\linewidth]
{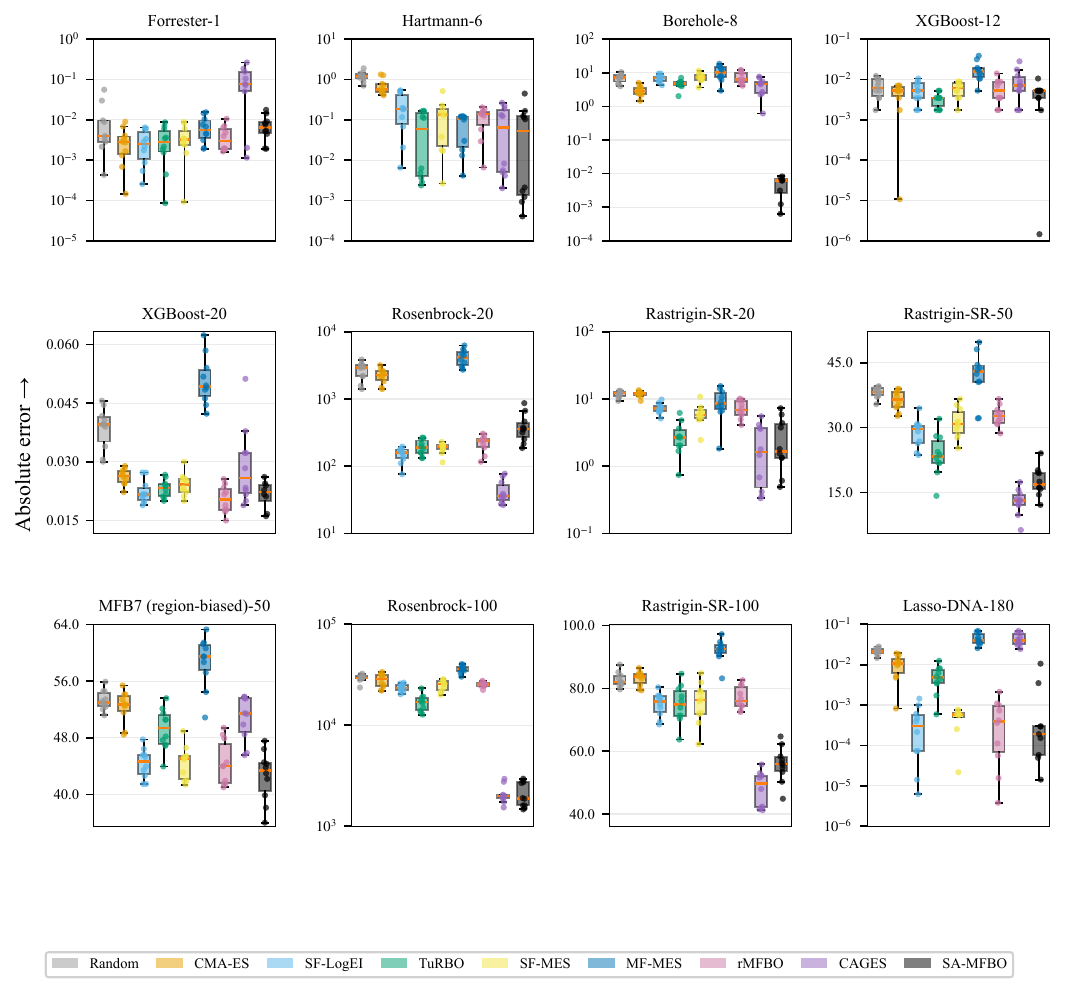}
\caption{Distribution across ten seeds of final best-observed
target-fidelity absolute error in the two-level regime. Boxes show the
interquartile range and median; whiskers extend to 1.5 times the
interquartile range.}
\label{fig:box2}
\end{figure}

\begin{figure}[t]
\centering
\includegraphics[width=\linewidth]
{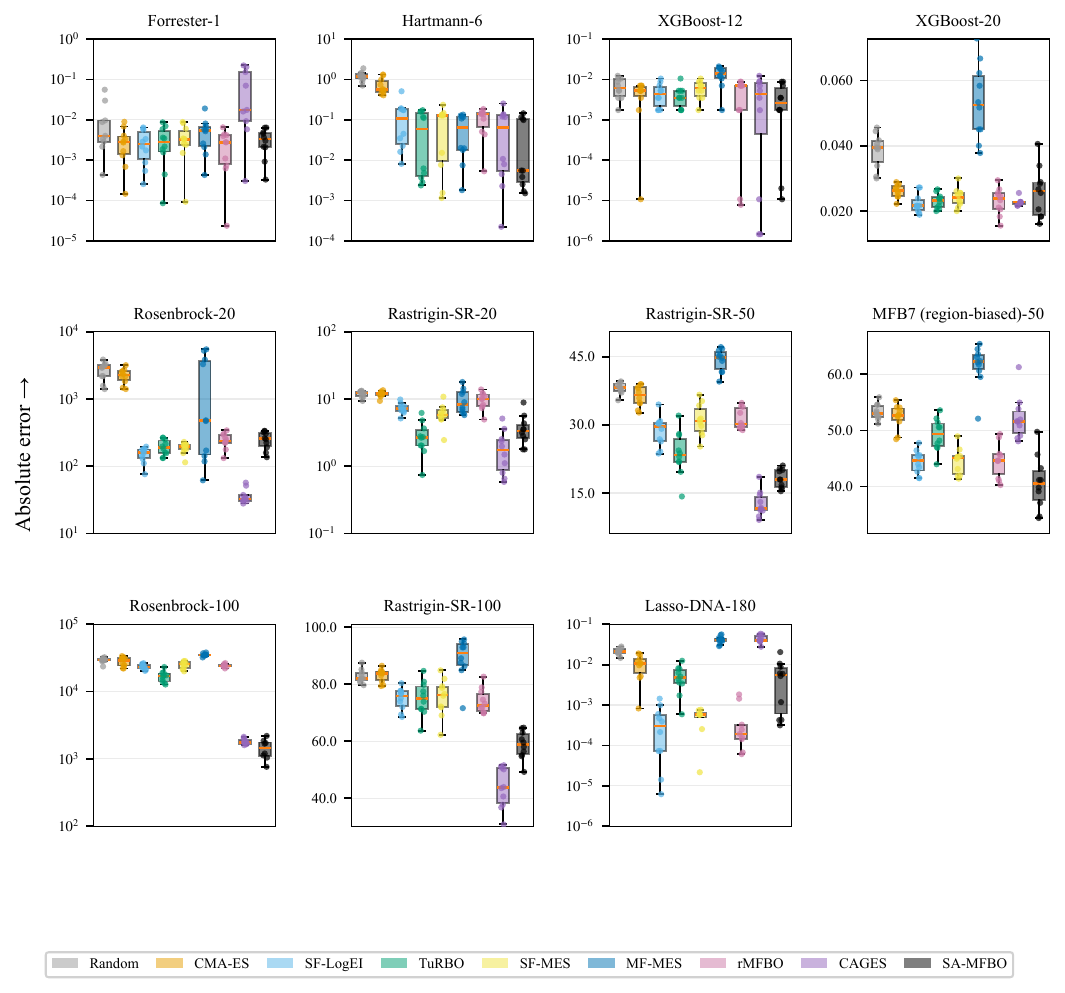}
\caption{Distribution across ten seeds of final best-observed
target-fidelity absolute error in the three-level regime. Borehole is
omitted.}
\label{fig:box3}
\end{figure}

Figures~\ref{fig:box2} and~\ref{fig:box3} show variation in final error across the ten matched seeds. They complement the median tables by illustrating dispersion, skewness, and outlying runs. Visual overlap between boxes is not a significance test. For the four main baselines, these distributions should be interpreted together with Table~\ref{tab:focused_significance}; the remaining comparisons are descriptive.

\subsection{Wall-Clock Cost}
\label{sec:wallclock}

\begin{figure}[t]
\centering
\includegraphics[width=\linewidth]
{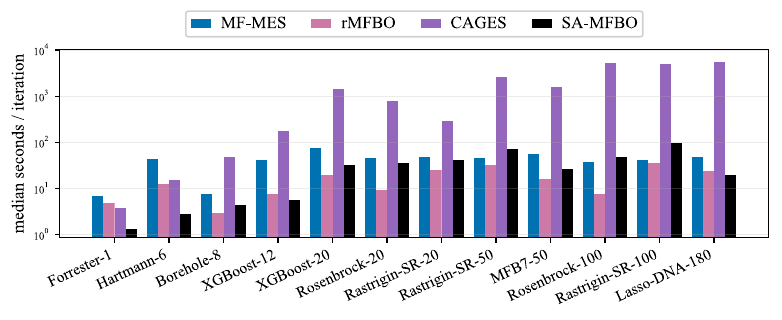}
\caption{Mean wall-clock time per optimisation round for
SA-MFBO and the eight baselines in the two-level regime.
For each method–benchmark combination, the per-seed mean is computed first and then aggregated across the ten
seeds.}
\label{fig:clock2}
\end{figure}

Figure~\ref{fig:clock2} evaluates the computational overhead of each optimisation method using wall-clock run time per optimisation round.
For each seed, the mean elapsed time per optimisation round is computed and then averaged across the ten seeds. The measurement includes model fitting, acquisition optimisation, and benchmark evaluations performed during the round. It is distinct from target-equivalent evaluation cost and should be interpreted together with optimisation performance and query allocation.

In conclusion, across all nine methods, SA-MFBO attains the best overall mean rank in both fidelity regimes, while several individual benchmarks favour CAGES, rMFBO, or single-fidelity controls. The extended comparison therefore suggests that the observed gains cannot be explained solely by acquisition choice, trust-region restriction, or generic derivative-free search. Inferential claims remain restricted to the four main baselines in Table~\ref{tab:focused_significance}; the additional comparisons are descriptive.

\section{Implementation Details}
\label{sec:implementationappendix}

This section provides the implementation details required for reproducibility, including numerical safeguards, hyperparameter settings, and benchmark-specific configurations omitted from the main paper for space. These implementation choices concern numerical execution only and do not modify the algorithms described in the main paper.

\subsection{Surrogate Models}

Inputs are normalised to the unit cube, and outputs are standardised
before GP fitting. The SA-MFBO target GP, discrepancy GPs, and fused GP use Mat\'ern-$5/2$ kernels with automatic relevance determination. Trainable hyperparameters are estimated by marginal-likelihood maximisation.

The target GP is fitted only to target-fidelity observations. For each
lower fidelity $m$, the discrepancy observations are

\[y_i^{(m)}-\mu_M(\vx_i^{(m)}),\]

and a separate discrepancy GP is fitted to these values. The corrected
observations

\[y_i^{(m)}-\mu_{\delta_m}(\vx_i^{(m)})\]

are combined with the target observations to fit the fused GP. The
target GP supports the value mechanism, whereas the fused GP ranks the
local candidates generated by the direction mechanism.

\subsection{Fixed SA-MFBO Configuration}

The first candidate-search region is the complete domain, $\cT_0=\cX$, as defined in \mainsubsec{Method}{Value Mechanism}. The internal trust-region length is initialised to $L_0=0.8$ and reset to this value after a restart.

The residual quantile follows the capped order statistic in \maineq{8}, with index
\[k_m=\min\!\left\{n_m,\left\lceil(n_m+1)(1-\alpha)\right\rceil\right\}.\]
With $\alpha=0.1$ and $n_m=7$ initial observations, $k_m=7$, so the quantile is finite and eligibility depends on the calibration factor. The capped statistic is an empirical screening rule without a finite-sample coverage guarantee.

\subsection{Budgets and Matched Initialisation}

Budgets include initialisation and are measured in target-fidelity
equivalents:
\[80\quad(d\leq12),\qquad120\quad(15\leq d\leq30),\]\\
\[150\quad(d\geq50).\]

The initialisation budget is 25 target-equivalent units for $d\leq30$ and 20 units for $d\geq50$.

For each seed, all methods use the same scrambled Sobol design in the
respective search domain. Single-fidelity methods allocate the complete
initialisation budget to the target fidelity, giving 25 target observations for $d\leq30$ and 20 for $d\geq50$.

Multi-fidelity methods use seven target observations and, in the
three-level regime, seven intermediate-fidelity observations. The
remaining initialisation budget is assigned to the lowest fidelity.
The exact allocations are shown in Table~\ref{tab:initallocation}.
\begin{table}[t]
\centering
\small
\setlength{\tabcolsep}{3pt}
\renewcommand{\arraystretch}{1.05}
\begin{tabular}{@{}ll@{}}
\toprule
Parameter & Value \\
\midrule
Residual level $\alpha$ & $0.1$ \\
Calibration constant $Q_0$ & $2$ \\
Eligibility threshold $C_{\min}$ & $0.3$ \\
SPSA probe pairs $k$ & $3$ \\
Probe coefficient $\mu_{\mathrm{coeff}}$ & $0.1$ \\
Target candidates $n_{\mathrm{hf}}$ & $3$ \\
BB safeguard interval & $[0.2,5]$ \\
Direction-budget share & $0.25$ \\
Dimension gate & $d\geq15$ \\
Portfolio learning rate $\eta$ & $0.8$ \\
Portfolio exploration $\gamma$ & $0.25$ \\
Initial trust-region length $L_0$ & $0.8$ \\
Trust-region range & $[0.05,1.0]$ \\
Success tolerance & $3$ \\
Failure tolerance &
$\max\{4,\min(\lfloor d/2\rfloor,10)\}$ \\
Direction-ray grid size & $257$ \\
\bottomrule
\end{tabular}
\caption{Fixed SA-MFBO configuration used for every benchmark,
dimension, seed, and fidelity regime.}
\label{tab:samfbo_config}
\end{table}
\begin{table}[b]
\centering
\small
\setlength{\tabcolsep}{4pt}
\begin{tabular}{@{}lccc@{}}
\toprule
Initial budget and regime
& Lower & Intermediate & Target \\
\midrule
25, two-level   & 179 & -- & 7 \\
20, two-level   & 129 & -- & 7 \\
25, three-level & 157 & 7  & 7 \\
20, three-level & 107 & 7  & 7 \\
\bottomrule
\end{tabular}
\caption{Matched multi-fidelity initialisation allocations.}
\label{tab:initallocation}
\end{table}

These allocations consume 24.9 and 19.9 target-equivalent units in the
two-level regime and approximately 24.914 and 19.914 units in the
three-level regime. MF-MES, rMFBO, CAGES, and SA-MFBO use the same
ordered Sobol design and fidelity allocation.

All experiments use the ten matched seeds 7100--7109. Each run seed
initialises Python's \texttt{random} module, NumPy, and PyTorch. The
same fixed configuration is used across all benchmarks, with no
benchmark-specific tuning.

\subsection{Probe Radius and Directional Search Interval}
\label{sec:mappings}

The safeguarded Barzilai--Borwein scale in \maineq{14} controls the
SPSA probe radius, while the trust region in \mainsubsec{Method}{Value Mechanism} defines the directional search interval. Let $t$ index completed direction rounds and define

\begin{equation}
\vs_t=\vc_t-\vc_{t-1},\qquad\vz_t=\hat{\vg}_t-\hat{\vg}_{t-1}.
\end{equation}

When $\vz_t^\top\vz_t>10^{-12}$,

\begin{equation}
\beta_t=\frac{\left|\vs_t^\top\vz_t\right|}{\vz_t^\top\vz_t},
\qquad
\bar\beta_t=\operatorname{clip}(\beta_t,0.2,5).
\label{eq:betaclip}
\end{equation}

Otherwise, the previous valid safeguarded value is retained. The value calculated at round $t$ controls the next eligible direction round.

Let $\vb_0$ and $\vb_1$ denote the physical lower and upper bounds.
The coordinatewise probe radius is

\begin{equation}
\boldsymbol{\mu}_t=\mu_{\mathrm{coeff}}\bar\beta_{t-1}L_t\frac{\vb_1-\vb_0}{2},
\qquad
\mu_{\mathrm{coeff}}=0.1.
\label{eq:mumap}
\end{equation}

For a Rademacher vector $\vdelta$, the nominal symmetric probes are
\[\vc_t\pm\boldsymbol{\mu}_t\odot\vdelta.\] When required, the pair is scaled uniformly to remain inside the global domain. If no feasible pair exists at the incumbent, the direction round is abandoned and the value mechanism is used for that round.

For the corrected unit direction
\[\boldsymbol{d}_t=\frac{\hat{\vg}_t}{\lVert\hat{\vg}_t\rVert},\]
the feasible search interval is

\begin{equation}
[t_{\min,t},t_{\max,t}]=\left\{s\in\R:\vc_t+s\boldsymbol{d}_t\in\cT_t
\right\}.
\end{equation}

The fused-GP posterior mean is evaluated on a uniform 257-point grid
over this interval, and the three highest-ranked points are evaluated
at the target fidelity. Thus, the probe radius controls gradient
estimation, whereas the trust region independently controls the extent
of the directional candidate search.

\subsection{Computational Environment}
\label{sec:sysconfig}

\begin{table}[t]
\centering
\small
\setlength{\tabcolsep}{3.5pt}
\begin{tabular}{@{}lll@{}}
\toprule
Component & Version & Role \\
\midrule
Python & 3.10.12 & runtime \\
PyTorch & 2.12.1 & CPU tensor backend \\
GPyTorch & 1.15.2 & GP inference \\
BoTorch & 0.16.1 & surrogate modelling \\
NumPy & 1.26.4 & numerical routines \\
SciPy & 1.12.0 & statistical tests \\
scikit-learn & 1.7.2 & datasets and CV \\
XGBoost & 3.2.0 & XGBoost objectives \\
LassoBench & \texttt{cb9702e} & Lasso-DNA objective \\
pycma & 4.4.4 & CMA-ES baseline \\
pandas & 2.3.3 & results aggregation \\
Matplotlib & 3.10.9 & figures \\
\bottomrule
\end{tabular}
\caption{Software environment used for the reported experiments.}
\label{tab:sysconfig}
\end{table}

The experiments were executed on university HPC compute nodes running
Ubuntu 22.04.5 LTS with Linux kernel 6.8. Each node contained two AMD
EPYC 7713 64-core processors and 1\,TB of RAM. NVIDIA A100-SXM4-80GB accelerators were available but were not used. All GP fitting, acquisition optimisation, and benchmark evaluations ran on CPUs in double precision (\texttt{torch.double}). Each method--benchmark--seed run executed in an independent worker process restricted to one BLAS/OpenMP thread, with up to eight workers running concurrently. Wall-clock results in Section~\ref{sec:wallclock} were measured under this configuration. The principal software versions are listed in
Table~\ref{tab:sysconfig}. The released repository provides both a
supported dependency specification and a frozen version lock. This section specifies the numerical configuration, resource allocation, and computing environment required for exact reproduction.

\end{document}